\documentclass[journal,10pt]{IEEEtran}
\usepackage[T1]{fontenc}
\usepackage{amsmath,amssymb,bm}
\usepackage{graphicx}
\usepackage{booktabs}
\usepackage{multirow}
\usepackage{microtype}
\usepackage{cite}
\usepackage{url}
\usepackage[hidelinks]{hyperref}
\hypersetup{pdftitle={Quad-Explorer: A Voxel-Centric Autonomous 3D Exploration System for Quadrupedal Search and Rescue in Complex Environments},pdfauthor={Zhe Chen, Han Zheng, Yifan Zhang, Yudong Huang, Ming Yang, Tong Qin},pdfsubject={Preprint},pdfkeywords={autonomous exploration, quadruped robots, search and rescue, terrain traversability, volumetric mapping, motion planning}}
\graphicspath{{figures/}}
\pdfpageattr{/Rotate 0}
\makeatletter
\def\@IEEENORMtitlevspace{0.25\baselineskip}
\def\@IEEEMINtitlevspace{0pt}
\renewcommand{\@IEEEfigurecaptionsepspace}{\vskip 3pt\relax}
\makeatother
\begin{document}
\bstctlcite{IEEEreferenceStyle}
\title{Quad-Explorer: A Voxel-Centric Autonomous 3D Exploration System for Quadrupedal Search and Rescue in Complex Environments}
\author{Zhe~Chen\textsuperscript{1}, Han~Zheng\textsuperscript{1},
Yifan~Zhang\textsuperscript{1}, Yudong~Huang\textsuperscript{1},
Ming~Yang\textsuperscript{1}, Tong~Qin\textsuperscript{1,*}%
\thanks{\raggedright\textsuperscript{1}Shanghai Jiao Tong University, Shanghai, China.\newline
\mbox{\{Zhe\_Chen, qintong\}@sjtu.edu.cn.}\newline
\textsuperscript{*}is the Corresponding author.}}
\pagestyle{plain}
\makeatletter
\IEEEaftertitletext{%
  \noindent\begin{minipage}{\textwidth}
  \centering
  \includegraphics[width=\textwidth]{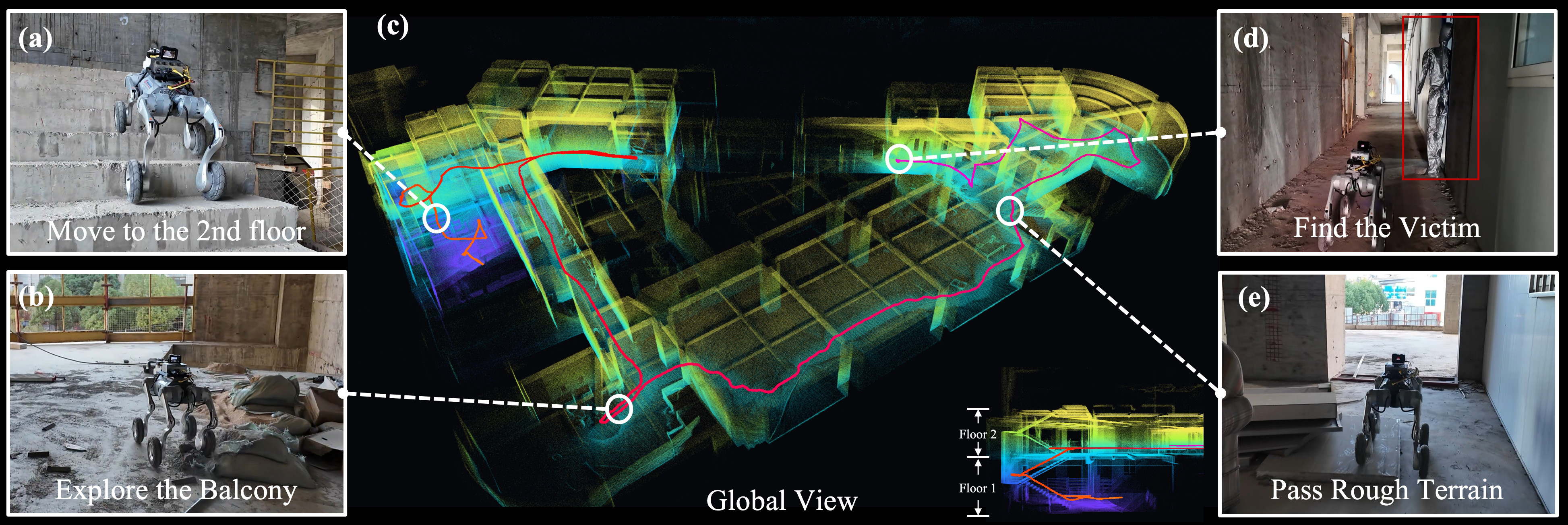}
  \def\@captype{figure}%
  \caption{Quad-Explorer enables autonomous 3D exploration for search-and-rescue operations in a complex multi-level rubble environment. (a) Ascending to the second floor via a staircase. (b) Exploring a cluttered balcony. (c) Reconstructed global 3D map and exploration trajectory, with a side view illustrating the inter-floor transition. (d) Detecting the designated victim target through visual perception. (e) Traversing rough terrain.}
  \label{fig:rescue_overview}
  \end{minipage}\par
  \vspace{6pt}%
}
\makeatother
\maketitle
\thispagestyle{plain}
\begin{abstract}
Autonomous 3D exploration is a fundamental capability for robots performing search-and-rescue operations in unknown and complex environments. The superior terrain adaptability of quadruped robots makes them particularly promising for such applications. However, exploiting their locomotion capabilities for autonomous exploration requires identifying traversable and reachable terrain from incomplete observations and coordinating exploration across different elevations. In this work, we present Quad-Explorer, a voxel-centric autonomous 3D exploration system for quadruped robots. We introduce a terrain-aware voxel mapping method that integrates environmental geometry, terrain traversability, and reachability into a shared 3D voxel map. Building upon this representation, we propose a reachability-guided global exploration planning method that employs dual-source frontier generation and working-band-guided task scheduling to coordinate the discovery of unknown terrain, further observation of partially observed terrain, and exploration across different elevations. Extensive simulations and real-world experiments demonstrate the effectiveness and robustness of Quad-Explorer, as well as its potential for autonomous search-and-rescue operations in complex unknown environments. Our project page is \url{https://zhechen003.github.io/Quad-Explorer/}, and the code will be made publicly available.
\end{abstract}
\section{Introduction}\label{sec:introduction}

\IEEEPARstart{R}{obots} deployed for search and rescue, industrial inspection, and underground facility surveying often need to operate autonomously in complex environments without prior maps. Recent advances in locomotion control and terrain adaptation have enabled quadruped robots to negotiate staircases, ramps, and irregular terrain, extending their operational range to areas that are difficult for conventional ground robots to access \cite{tranzatto2022cerberus,wellhausen2023artplanner}. However, locomotion capability alone is insufficient for autonomous operation. In unknown environments, robots must actively acquire environmental information, identify terrain that supports locomotion, and make exploration decisions based on their evolving knowledge of the environment. Autonomous 3D exploration is therefore essential to exploiting the locomotion capabilities of quadruped robots in complex real-world environments.

Environmental mapping forms the foundation of autonomous exploration. For quadruped robots, environmental occupancy alone is insufficient to determine where the robot can move. Supporting surfaces must be distinguished from surrounding obstacles, and motion connectivity must be established between terrain surfaces at different elevations \cite{yang2025pct,zhu2026multifloor}. During exploration, however, occlusions and sparse measurements may leave terrain traversability undetermined and interrupt the establishment of terrain connectivity \cite{park2025cute}. A mapping method for autonomous quadruped exploration must therefore jointly represent environmental geometry, terrain traversability, and reachability, allowing these properties to be updated as new observations become available.

Frontier-based exploration and hierarchical planning have substantially advanced autonomous exploration in large-scale environments \cite{yamauchi1997frontier,zhou2021fuel,cao2021tare}. For quadruped robots, terrain information determines both which exploration targets are reachable and where additional observations are required. Further observation of partially observed terrain may reveal new motion connections and extend the accessible region. Moreover, exploration tasks distributed across different elevations introduce additional challenges in global task organization. Frequent transitions between elevations increase travel costs and repeated traversal of complex terrain, while ramps and staggered platforms make fixed floor divisions inadequate for describing general terrain connectivity. Recent studies on terrain-aware and multi-floor exploration have incorporated traversability and spatial connectivity into exploration decisions \cite{zhu2026multifloor,kulkarni2022gbplanner2,yuan2026raem}. Coordinating the discovery of unknown terrain, further observation of partially observed terrain, and exploration across different elevations remains an important problem in autonomous quadruped exploration.

To address these challenges, we present Quad-Explorer, a voxel-centric autonomous 3D exploration system for quadruped robots operating in large-scale, complex environments. Environmental mapping and global exploration planning rely on common information about environmental geometry, observation states, and terrain connectivity. We therefore adopt a shared 3D voxel map in which these properties are associated with their corresponding spatial units. This representation allows the global exploration planner to directly exploit terrain information accumulated during mapping to identify exploration opportunities, generate reachable targets, and organize exploration across different elevations.

The core of Quad-Explorer consists of two components: Terrain-Aware Voxel Mapping and Reachability-Guided Global Exploration Planning. Built upon Boundary Map \cite{tang2026boundarymap}, the mapping method incorporates terrain traversability and directed reachability analysis into incremental volumetric mapping. A terrain-aligned body collision model and extended motion transitions facilitate terrain assessment and connectivity establishment under incomplete observations. The global exploration planner generates two complementary types of frontiers from reachable terrain and introduces working-band-guided task scheduling to coordinate exploration within individual terrain regions and transitions across elevations. The resulting global paths are executed using SCAN-Planner \cite{zheng2026scan}, and new observations acquired during robot motion continuously update the map and exploration tasks.

We evaluate Quad-Explorer through comparative simulations, ablation studies, computational performance analysis, and extensive real-world experiments. The system enables quadruped robots to autonomously explore large-scale multi-floor buildings using onboard computational resources. Furthermore, by incorporating visual perception, Quad-Explorer supports target search during autonomous exploration, as demonstrated by the search-and-rescue application in a complex multi-level rubble environment shown in Fig.~\ref{fig:rescue_overview}.

The main contributions of this work are summarized as follows:

\begin{itemize}
\item \textbf{A complete voxel-centric autonomous 3D exploration system for quadruped robots.} By integrating environmental and terrain understanding with global exploration planning through a shared 3D voxel map, the system enables autonomous exploration in large-scale, complex 3D environments.
\item \textbf{A terrain-aware voxel mapping method for autonomous quadruped exploration.} A terrain-aligned body collision model and directed motion transitions establish terrain traversability and reachability from incomplete observations, integrating terrain information with incremental volumetric mapping.
\item \textbf{A reachability-guided global exploration planning method.} Dual-source frontier generation and working-band-guided task scheduling coordinate the discovery of unknown terrain, further observation of partially observed terrain, and exploration across different elevations.
\end{itemize}

The remainder of this paper is organized as follows. Section~\ref{sec:related} reviews related work. Section~\ref{sec:overview} presents the system overview of Quad-Explorer. Sections~\ref{sec:mapping} and~\ref{sec:exploration} describe terrain-aware voxel mapping and reachability-guided global exploration planning, respectively. Section~\ref{sec:experiments} presents experimental results and practical applications, followed by conclusions in Section~\ref{sec:conclusion}.

\section{Related Work}\label{sec:related}

\subsection{Volumetric Mapping}

Autonomous exploration requires a spatial representation that distinguishes observed structures, free space, and unknown regions. Three-dimensional occupancy maps preserve environmental geometry and observation states and have been widely used in robotic navigation and exploration. As the explored environment grows, computational and storage requirements become increasingly important. Approaches such as OctoMap, UFOMap, and Wavemap employ hierarchical representations and multiresolution compression to improve volumetric mapping efficiency \cite{hornung2013octomap,duberg2020ufomap,reijgwart2023wavemap}. Boundary Map represents the environment through spatial boundaries, combining sparse global storage with dense local processing to support large-scale occupancy mapping. Its successor, D-BDM, further improves the efficiency of map updates \cite{tang2026boundarymap,tang2026dbdm}.

While volumetric occupancy maps preserve the geometry of complex environments, occupancy states alone do not distinguish obstacles from surfaces that support locomotion or describe motion connectivity between these surfaces. For autonomous quadruped exploration, environmental observations must therefore be associated with terrain properties relevant to robot motion. In this work, we build upon Boundary Map and incorporate terrain traversability and reachability analysis into incremental volumetric mapping, allowing environmental geometry and terrain information to be maintained within a shared representation.

\begin{figure*}[!t]
\centering
\includegraphics[width=\textwidth]{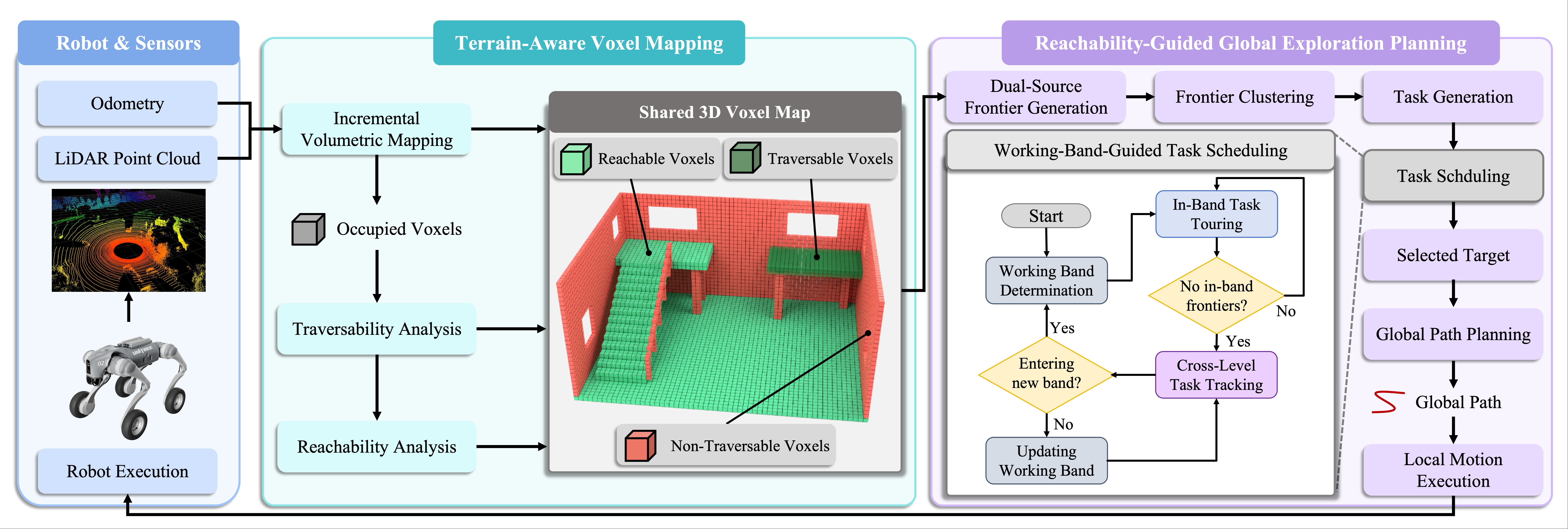}
\caption{System overview of Quad-Explorer. Terrain-aware voxel mapping integrates environmental geometry, terrain traversability, and reachability into a shared 3D voxel map. Reachability-guided global exploration planning exploits this representation to generate exploration tasks, coordinate in-band touring and cross-level tracking, and search for global paths along reachable terrain. The resulting paths are executed by SCAN-Planner, with newly acquired observations continuously updating the map and closing the autonomous exploration loop.}
\label{fig:pipeline}
\end{figure*}

\subsection{Terrain Representation and Analysis for Ground Robots}

Environmental maps for ground robots need to represent both surrounding geometry and the terrain that supports locomotion. Elevation maps organize terrain heights through two-dimensional spatial indexing, providing a compact representation for terrain analysis and motion planning \cite{fankhauser2018probabilistic,miki2022gpu}. However, in environments containing staircases, overlapping passages, and multiple floors, several supporting surfaces may coexist at the same horizontal location. Multi-level surface maps and point-cloud tomography address this limitation by preserving terrain surfaces at different elevations and their spatial relationships \cite{yang2025pct,triebel2006multilevel}. Volumetric representations provide an alternative that directly retains both multi-level terrain and its surrounding occupancy geometry.

Terrain traversability depends on the relationship between environmental geometry and the locomotion capabilities of the robot. Existing approaches evaluate traversability through terrain geometry, support conditions, body clearance, and motion risks \cite{wellhausen2023artplanner,fan2021step}. Learning-based methods further exploit locomotion policies and terrain interaction experience to estimate traversability in relation to the capabilities of a particular robot \cite{frey2022traversability,bricarello2026experience}.

Beyond local traversability, terrain connectivity determines whether a traversable surface can be reached from the robot's current position. This distinction is particularly important in multi-level environments, where spatially adjacent surfaces may belong to disconnected motion regions. Multi-Floor Exploration incrementally expands reachable terrain from the robot's current support and maintains graph connectivity for exploration in complex 3D environments \cite{zhu2026multifloor}. In this work, terrain properties and motion connections are established directly on measured support voxels. Terrain-aligned collision evaluation and directed motion transitions accommodate terrain inclination and local observation gaps, allowing traversability and reachability to be updated together with environmental occupancy.

\subsection{Autonomous Exploration in Complex 3D Environments}

Autonomous exploration determines where additional environmental observations are required and organizes robot motion to acquire them. Frontier-based methods generate exploration targets along boundaries between known and unknown space \cite{yamauchi1997frontier}, while next-best-view methods select observation poses according to their expected information gain \cite{bircher2016nbvp}. As the explored environment grows, individual observation decisions must be coordinated with global travel to reduce redundant motion. Hierarchical approaches such as FUEL and TARE coordinate local information acquisition and global task organization at different planning scales \cite{zhou2021fuel,cao2021tare}, while FALCON incorporates coverage paths over unexplored regions to guide local frontier visits \cite{zhang2025falcon}.

For ground and legged robots, exploration decisions are additionally governed by terrain-dependent motion conditions. Existing systems incorporate terrain support, traversability, and motion risks into exploration target selection and planning \cite{tranzatto2022cerberus,kulkarni2022gbplanner2,morrell2024nebula}. In unknown environments, incomplete observations may also affect the assessment of terrain traversability. CUTE-Planner incorporates terrain estimation confidence alongside volumetric information gain, encouraging additional observations to improve terrain estimation \cite{park2025cute}. Exploration in complex terrain therefore involves both discovering unknown regions and acquiring further measurements to determine the motion properties of partially observed terrain.

The terrain adaptability of quadruped robots further extends autonomous exploration to environments connected by staircases, ramps, and multi-level structures. RAEM employs an elevation-aware topology to organize multi-floor exploration and incorporates staircase-specific planning mechanisms to facilitate inter-floor transitions \cite{yuan2026raem}. Multi-Floor Exploration organizes exploration through an incremental reachable graph and exploits structural priors across floors \cite{zhu2026multifloor}. For embodied object search, TravExplorer similarly utilizes traversable terrain through support-based frontiers and cross-floor task organization \cite{zheng2026travexplorer}.

\begin{figure}[!t]
\centering
\includegraphics[trim=0 4.8bp 0 0,clip,width=.90\columnwidth]{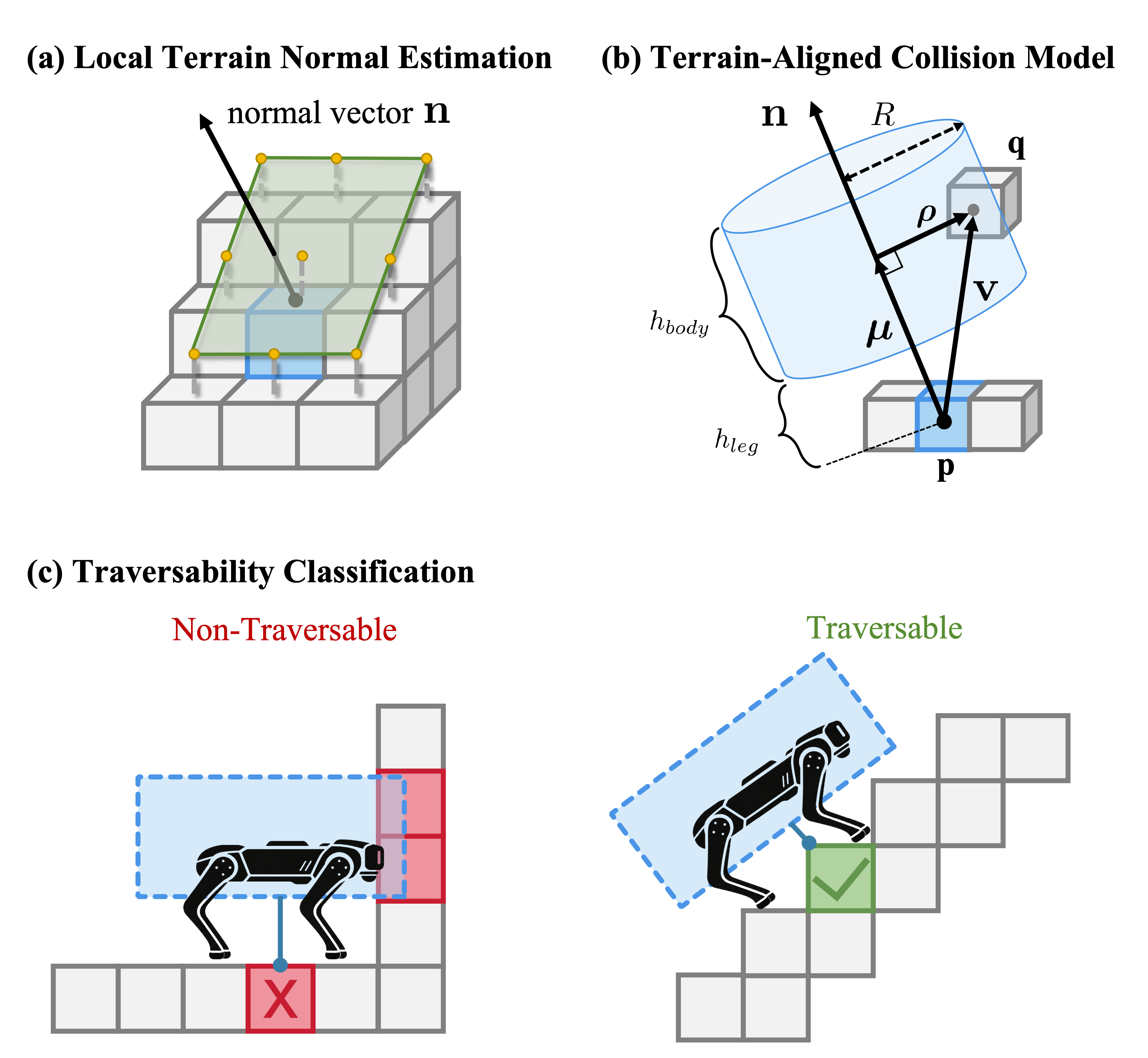}
\caption{Terrain traversability analysis using a terrain-aligned body collision model. (a) Local terrain normal estimation from neighboring measured surface heights. (b) A finite cylindrical body model aligned with the estimated terrain normal. (c) Traversability classification through body collision evaluation, distinguishing obstructed terrain from admissible supporting surfaces such as stair treads.}
\label{fig:traversability}
\end{figure}

In this work, we generate spatial and observation frontiers directly from the shared voxel map to address complementary exploration demands around reachable terrain. To coordinate exploration across different elevations, we establish a working band from actual robot motion rather than predefined floor boundaries. The working band constrains both exploration task classification and connecting paths, coordinating exploration within terrain regions with continuous cross-level transitions.

\section{System Overview}\label{sec:overview}

The overall architecture of Quad-Explorer is illustrated in Fig.~\ref{fig:pipeline}. The system consists of two core components: Terrain-Aware Voxel Mapping and Reachability-Guided Global Exploration Planning, which share a common 3D voxel map.

\subsection{Voxel-Centric Spatial Representation}

Quad-Explorer adopts three-dimensional voxels as the fundamental spatial units for representing environmental information. The map distinguishes occupied, free, and unknown space while preserving terrain surfaces at different elevations within the same horizontal location. To support online mapping in large-scale environments, we adopt the sparse global storage and dense local processing scheme of Boundary Map \cite{tang2026boundarymap}.

In addition to occupancy states, terrain properties are associated with their corresponding support voxels. Traversability characterizes whether a locally observed terrain support satisfies the robot's motion requirements. Candidate supports with insufficient measurement evidence are retained in a pending observation state for further assessment. Reachability is further determined from the connectivity of traversable supports relative to the robot's current position.

These properties describe different aspects of the environment. A traversable support is represented by occupied terrain geometry, while only supports connected to the robot's current position through admissible motion transitions are considered reachable. Pending terrain represents observed supports requiring additional measurements, whereas unknown space has not yet been sufficiently observed.

\begin{figure}[!t]
\centering
\includegraphics[trim=0 150bp 0 0,clip,width=\columnwidth]{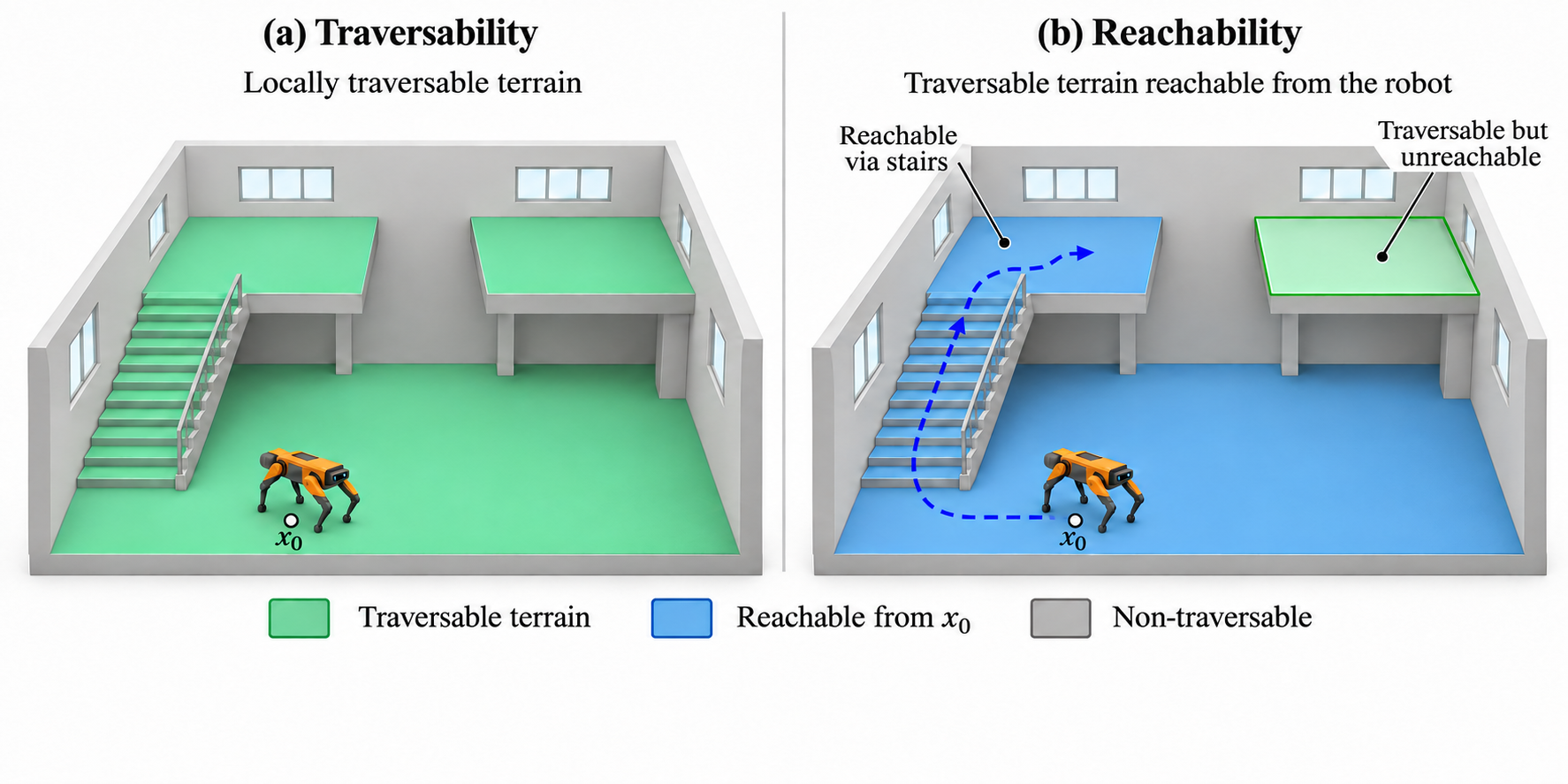}
\caption{Illustration of the distinction between terrain traversability and reachability. (a) Both elevated platforms satisfy the local traversability requirements. (b) Reachability depends on terrain connectivity from the robot's current position. The platform connected by stairs is reachable, whereas the other remains traversable but unreachable.}
\label{fig:traversability_reachability}
\end{figure}

By associating environmental geometry, observation states, and terrain attributes within the same voxel representation, the global exploration planner can directly identify exploration opportunities around reachable terrain and organize exploration tasks according to terrain connectivity.

\subsection{System Architecture}

The system takes LiDAR point clouds and odometry as its primary inputs. The Terrain-Aware Voxel Mapping module (Section~\ref{sec:mapping}) integrates incoming observations into the volumetric map and accumulates measurements of terrain supports. Traversability analysis evaluates local terrain properties, followed by reachability analysis that establishes directed motion connections between traversable supports and determines the regions accessible from the robot's current position.

Based on the continuously updated map, the Reachability-Guided Global Exploration Planning module (Section~\ref{sec:exploration}) generates spatial and observation frontiers, which are subsequently organized into exploration tasks through clustering and target generation. Working-band-guided task scheduling determines the current exploration target by coordinating in-band task touring and cross-level task tracking. A global path connecting the robot to the selected target is then searched along reachable terrain.

The global path is supplied to SCAN-Planner \cite{zheng2026scan} for local motion execution, with its free-space representation adapted to the reachable terrain in the shared map. Mapping and global exploration planning operate asynchronously at their respective update rates. New observations acquired during robot motion continuously update the map and exploration tasks, closing the autonomous exploration loop.

\section{Terrain-Aware Voxel Mapping}\label{sec:mapping}

To support autonomous quadruped exploration in complex 3D environments, we incorporate terrain traversability and reachability analysis into incremental volumetric mapping. Environmental observations are accumulated to identify terrain supports, assess their local motion properties, and establish connectivity between supports at different elevations.

\subsection{Incremental Volumetric Mapping}\label{subsec:volumetric}

We adopt the volumetric representation of Boundary Map \cite{tang2026boundarymap}, which preserves occupied, free, and unknown space while supporting large-scale online mapping through sparse global storage and dense local processing. Given the map resolution $r$, we denote a voxel index by $\mathbf{p}=(p_x,p_y,p_z)$ and its center by $\mathbf{c}_{\mathbf{p}}=r\mathbf{p}$. Occupied structures and spatial boundaries are stored in vertical voxel columns, while a sliding window around the robot facilitates measurement integration and spatial queries.

LiDAR measurements and their associated sensor poses are used to obtain occupied and free-space observations through raycasting. Occupancy information is integrated through scan-wise log-odds updates, with an occupancy latch maintaining previously established occupied structures.

For terrain analysis, we additionally accumulate the measurement count, mean height, and height range of returns associated with occupied voxels. These measurements characterize potential terrain supports and provide the geometric information required for subsequent traversability assessment. As the map evolves, affected voxels and their neighboring terrain supports are incrementally reevaluated.

\begin{figure}[!t]
\centering
\includegraphics[width=.81\columnwidth]{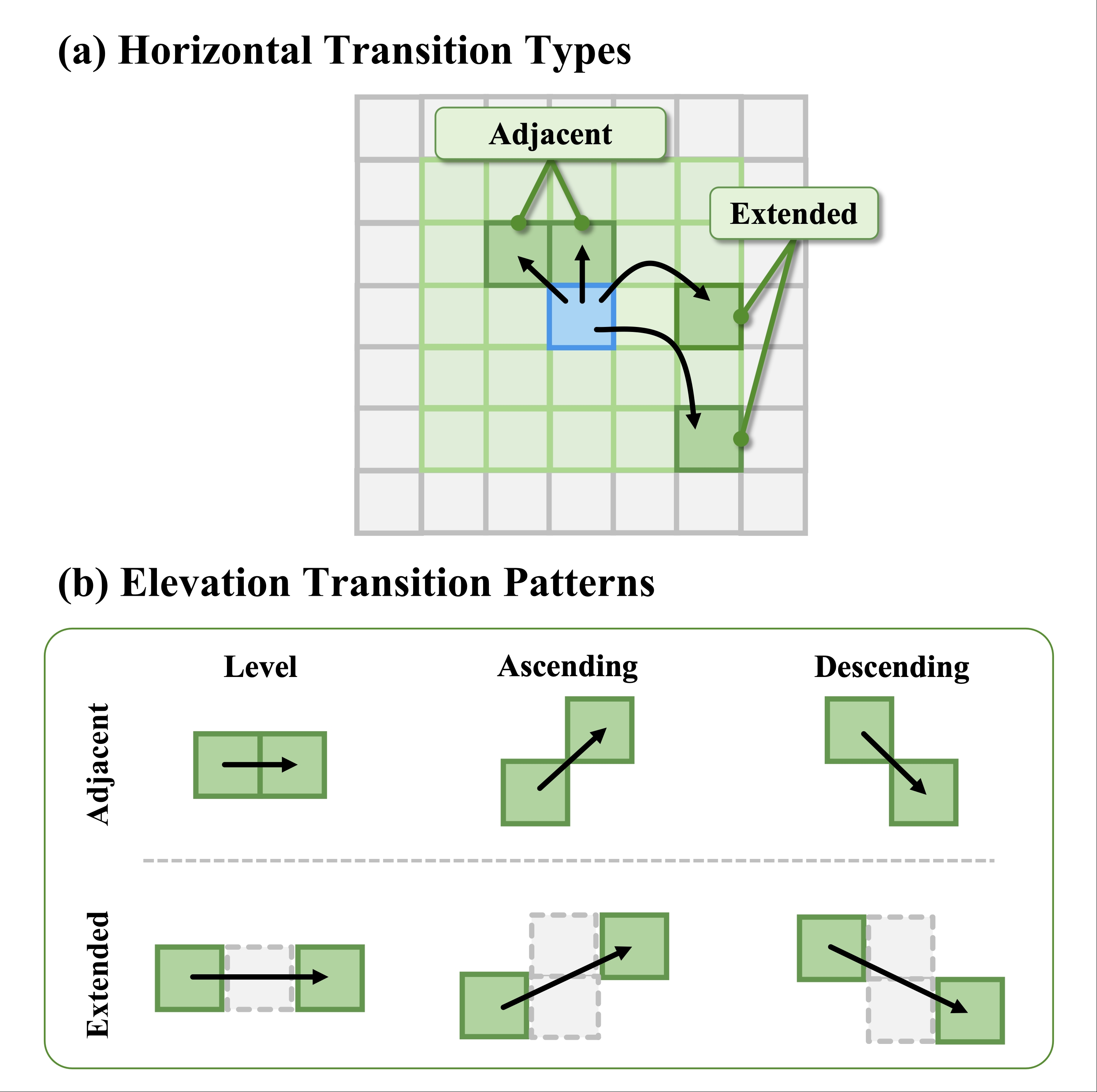}
\caption{Motion transitions between traversable support voxels. (a) Adjacent and extended transitions accommodate different horizontal motion spans. (b) Both transition types support level, ascending, and descending motion under the corresponding elevation and body-clearance constraints. Extended transitions accommodate local observation gaps and voxel discretization effects, improving terrain connectivity.}
\label{fig:reachability}
\end{figure}

\subsection{Traversability Analysis}\label{subsec:traversability}

For quadruped robots, occupied structures include both obstacles, such as walls, and surfaces that support locomotion, such as ground, stair treads, and platforms. We evaluate terrain traversability using measured support evidence and a terrain-aligned body collision model.

To reduce fragmentation of terrain supports caused by measurement noise and voxel discretization, we merge thin surface observations distributed across adjacent height indices within a voxel column according to their measured mean heights and height ranges. For a candidate support $\mathbf p$, observation sufficiency is evaluated from measurements of both the support itself and its surrounding terrain:

\begin{equation}
n_p\geq n_{\min},\qquad
\sum_{q\in\mathcal N_p}n_q\geq N_{\min},
\label{eq:support_evidence}
\end{equation}

where $n_p$ is the accumulated measurement count of the candidate support, $\mathcal N_p$ denotes its occupied support neighborhood with bounded horizontal and vertical extents, and $n_{\min}$ and $N_{\min}$ are the individual and neighborhood measurement thresholds, respectively. We also examine independently observed surfaces within a limited vertical range above the candidate in the same column to exclude subsurfaces covered by other terrain structures.

During stair and slope traversal, the quadruped body may tilt with the underlying terrain. To approximate terrain-dependent body clearance, we estimate the local terrain normal at each candidate support. As shown in Fig.~\ref{fig:traversability}(a), height-compatible surface samples are selected from the eight neighboring horizontal columns. Given their relative horizontal positions $(\Delta x_j,\Delta y_j)$ and measured height differences $\Delta z_j$ with respect to the candidate support, the local terrain normal is obtained through plane fitting:

\begin{equation}
\begin{aligned}
(a^*,b^*)&=\arg\min_{a,b}
\sum_j(\Delta z_j-a\Delta x_j-b\Delta y_j)^2,\\
\mathbf n&=
\frac{(-a^*,-b^*,1)^\top}
{\sqrt{1+(a^*)^2+(b^*)^2}},
\end{aligned}
\label{eq:terrain_plane}
\end{equation}

where $\mathbf n$ is the estimated unit normal. When neighboring observations are insufficient to determine the local plane orientation, the vertical direction is used as the reference direction of the body model.

As illustrated in Fig.~\ref{fig:traversability}(b), a finite cylindrical body model is constructed along the terrain normal, with the support voxel center as its reference. Let $\mathbf v$ denote the displacement of an arbitrary spatial point from the support center. Its axial and radial distances relative to the cylinder axis are given by

\begin{equation}
\mu=\mathbf n^\top\mathbf v,\qquad
\rho=\|\mathbf v-\mu\mathbf n\|_2.
\label{eq:body_distances}
\end{equation}

The body volume is defined by the following geometric conditions:

\begin{equation}
\rho\leq R,\qquad
h_{\mathrm{leg}}\leq\mu\leq
h_{\mathrm{leg}}+h_{\mathrm{body}},
\label{eq:body_region}
\end{equation}

where $R$ is the cylinder radius, $h_{\mathrm{leg}}$ is the axial offset from the support center to the lower end of the cylinder, and $h_{\mathrm{body}}$ is the axial length of the body model. Body clearance is evaluated by checking geometric intersections between the terrain-aligned cylinder and surrounding occupied voxels with sufficient measurement evidence. As illustrated in Fig.~\ref{fig:traversability}(c), the alignment accounts for variations in body orientation when assessing supporting surfaces on inclined terrain.

Based on measurement evidence and geometric feasibility, we classify candidate terrain into three states: Traversable, Non-Traversable, and Pending Observation. Supports with sufficient measurement evidence that satisfy terrain structure and body-clearance requirements are classified as traversable. Candidates with explicit structural conflicts or body collisions are classified as non-traversable, while geometrically admissible candidates with insufficient measurement evidence are retained in the pending observation state.

Affected terrain supports are reevaluated as new observations become available. Pending supports can motivate additional observations during exploration and may subsequently become valid traversable supports.

\begin{figure}[!t]
\centering
\includegraphics[width=.90\columnwidth]{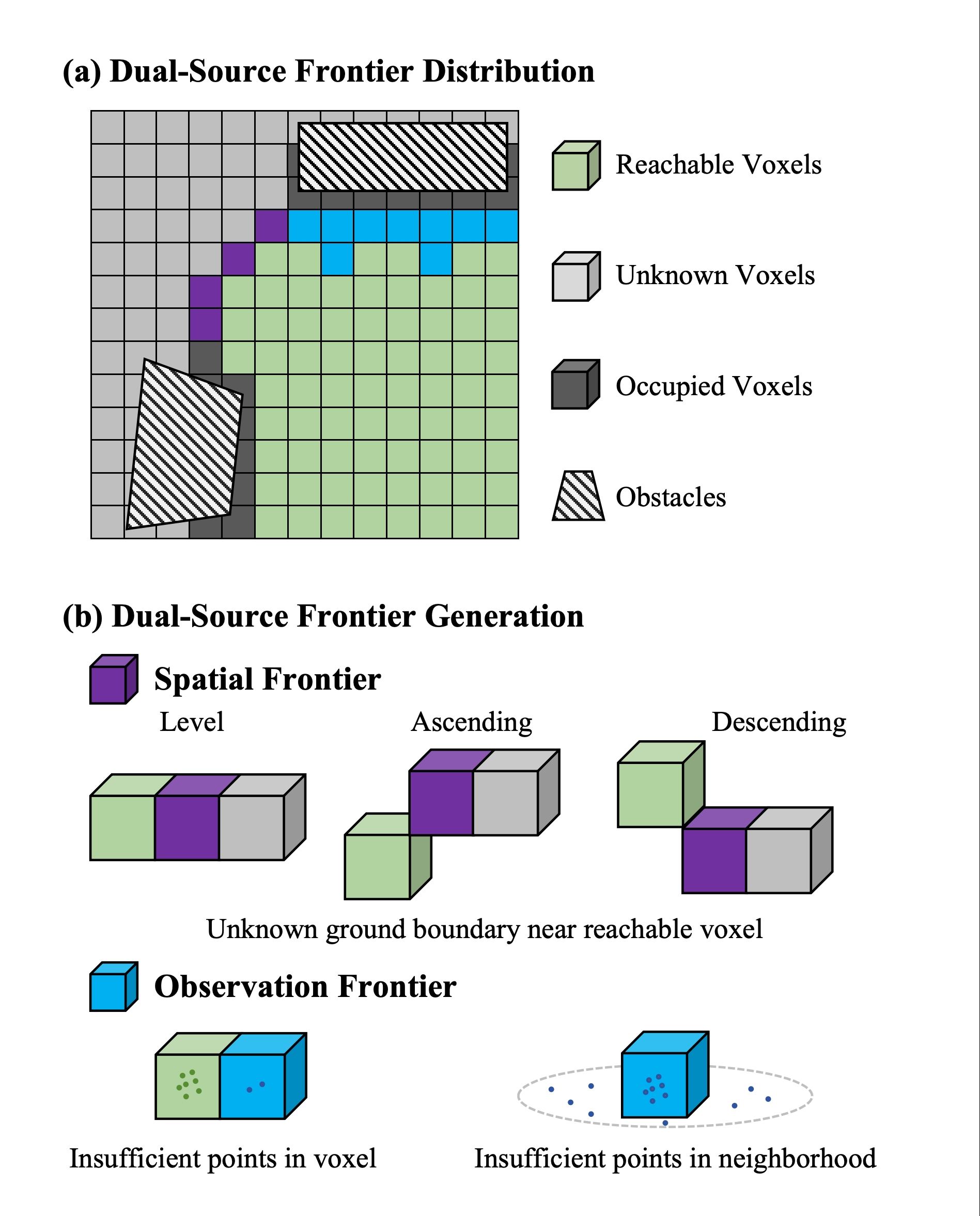}
\caption{Dual-source frontier generation for autonomous quadruped exploration. (a) Distribution of spatial frontiers (purple) and observation frontiers (blue) around reachable terrain. (b) Spatial frontiers capture potential level, ascending, and descending extensions into unknown terrain, while observation frontiers identify pending terrain with insufficient measurements within the voxel itself or its neighborhood. Together, they guide the discovery of unknown terrain and the refinement of partially observed terrain.}
\label{fig:frontiers}
\end{figure}

\subsection{Reachability Analysis}\label{subsec:reachability}

Local terrain traversability does not necessarily imply reachability from the robot's current position. As illustrated in Fig.~\ref{fig:traversability_reachability}(a), both elevated platforms satisfy the local motion requirements of the robot and are therefore classified as traversable terrain. However, from the robot's current position in Fig.~\ref{fig:traversability_reachability}(b), only the platform connected by stairs can be reached. The other platform remains unreachable despite its local traversability. Terrain reachability therefore depends on the motion connectivity between traversable surfaces.

To establish this connectivity, we construct a directed motion graph $\mathcal G=(\mathcal V,\mathcal E)$ directly on eligible traversable support voxels, where $\mathcal V$ denotes the support nodes and $\mathcal E$ represents directed motion connections established according to the locomotion capabilities of the quadruped robot.

As shown in Fig.~\ref{fig:reachability}(a), motion transitions between supports are categorized into adjacent and extended transitions according to their horizontal extent. Adjacent transitions connect supports in neighboring voxel columns, while extended transitions connect supports with a horizontal index span of two voxels within a limited motion range. Local observation gaps and voxel discretization may interrupt connectivity even when the surrounding terrain is traversable. Extended transitions accommodate such gaps by establishing connections between traversable supports under the corresponding geometric constraints. According to their elevation changes, both transition types are further categorized into level, ascending, and descending patterns, as illustrated in Fig.~\ref{fig:reachability}(b).

Let $(d_x,d_y,d_z)$ denote the voxel index displacement between two supports. The horizontal distance constraint for extended transitions and the elevation constraint for all transition types are given by

\begin{equation}
\begin{aligned}
r\sqrt{d_x^2+d_y^2}&\leq R_{\mathrm{ext}},\\
-h_{\mathrm{down}}\leq rd_z&\leq h_{\mathrm{up}},
\end{aligned}
\label{eq:stepbounds}
\end{equation}

where $R_{\mathrm{ext}}$ is the maximum permitted horizontal distance for extended transitions, and $h_{\mathrm{up}}$ and $h_{\mathrm{down}}$ denote the maximum step-up and step-down heights, respectively. Independently specified ascending and descending limits allow the graph to represent direction-dependent terrain connectivity.

Additional geometric conditions are evaluated according to the transition type. Orthogonal adjacent transitions are established based on endpoint traversability and elevation differences. Level diagonal transitions require traversable lateral supports on both sides at the destination elevation, while diagonal transitions involving elevation changes may also be established through intermediate body-clearance checks. For extended transitions, we examine the intermediate voxel columns intersected or touched by the horizontal line segment connecting the two supports. These columns are checked for occupied obstacles within a body inspection height range above the lower endpoint, with the ascending height additionally limited to one voxel.

Once motion connections have been established, flood-fill propagation along directed edges starts from the valid support associated with the robot's current pose, yielding the reachable terrain set $\mathcal{R}$. As new terrain observations become available, newly established traversable supports are incorporated into the reachable region through admissible motion connections. When map updates invalidate supports or motion connections, reachability is reevaluated from the current valid support.

The reachable terrain set $\mathcal{R}$ is subsequently used for exploration task generation, scheduling, and global path planning in Section~\ref{sec:exploration}.

\section{Reachability-Guided Global Exploration Planning}\label{sec:exploration}

Using the reachable terrain and observation states established in Section~\ref{sec:mapping}, we generate exploration frontiers and associate them with reachable navigation targets. Working-band-guided task scheduling coordinates exploration across different elevations, and global paths are generated along reachable terrain for subsequent motion execution.

\begin{figure}[!t]
\centering
\includegraphics[width=.81\columnwidth]{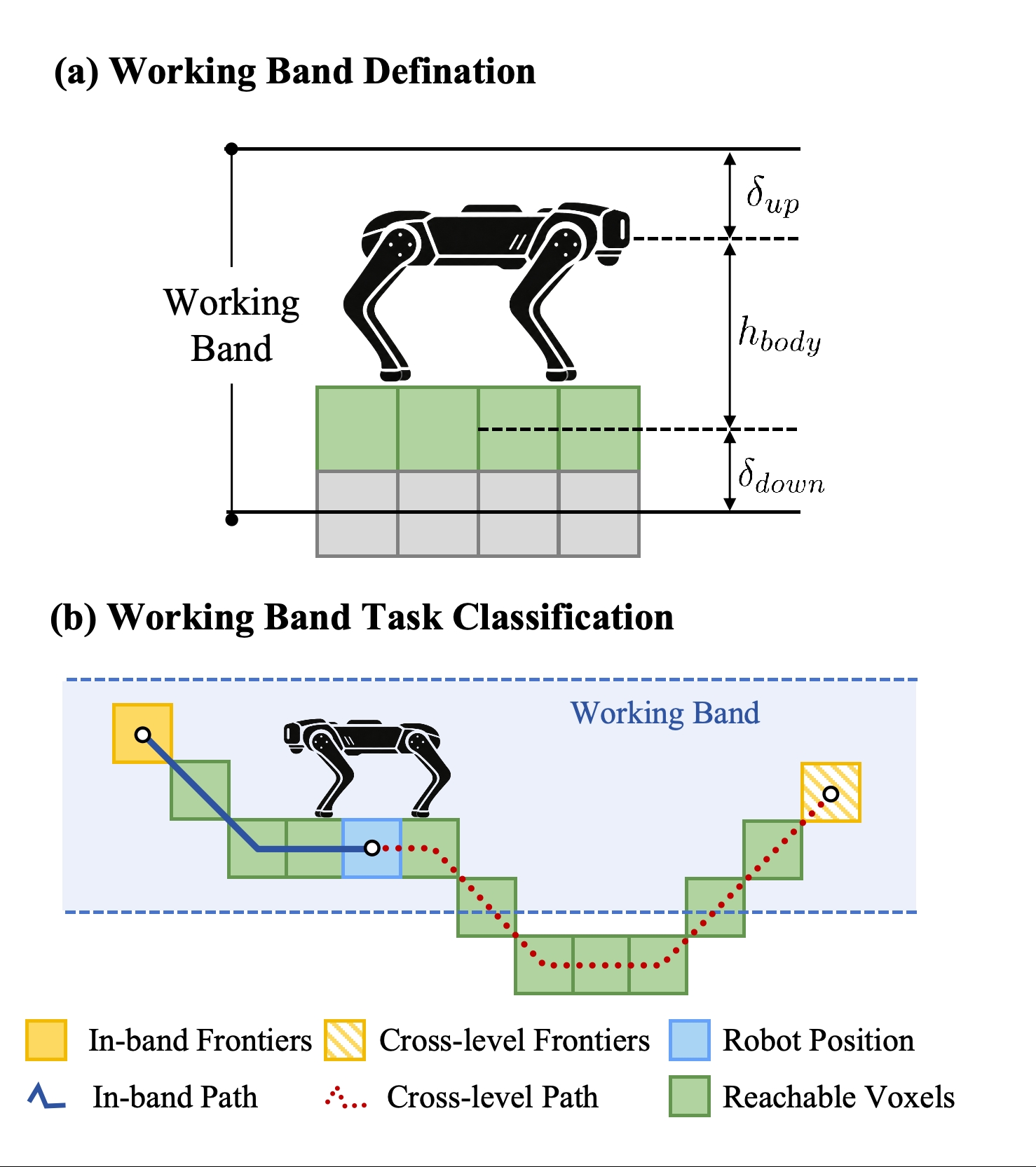}
\caption{Working band definition and terrain-connectivity-aware task classification. (a) The working band is established from the robot's terrain support height, body height, and vertical margins. (b) An in-band task requires both its frontier cluster center and a complete connecting path to lie within the working band. The frontier on the right is classified as a cross-level task because reaching it requires traversing terrain outside the band, despite its location within the band.}
\label{fig:band}
\end{figure}

\begin{figure}[!t]
\centering
\includegraphics[trim=0 7.2bp 0 0,clip,width=.90\columnwidth]{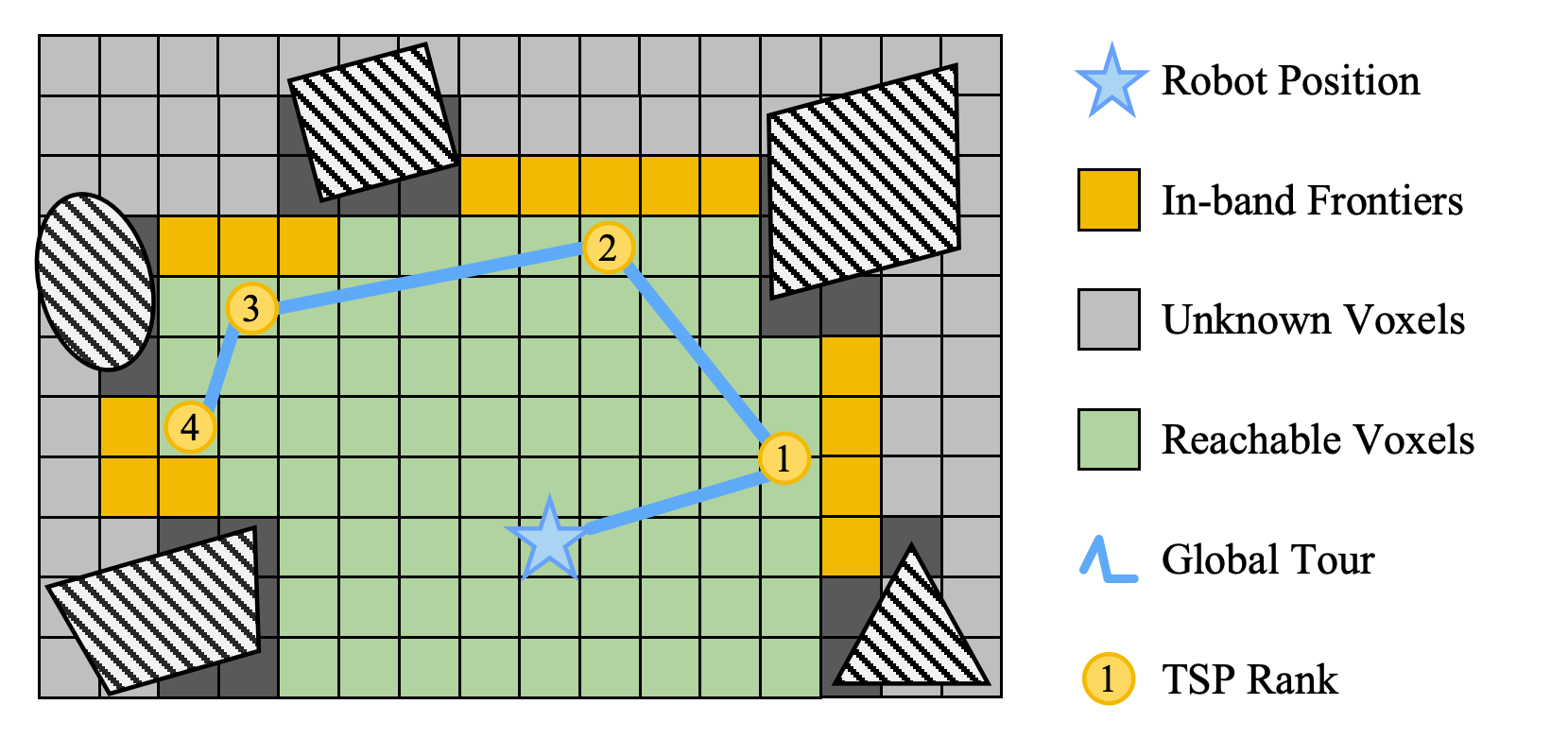}
\caption{Open-tour planning for in-band exploration tasks. The visiting order is determined according to band-constrained travel costs and turning penalties. The blue line represents the planned tour starting from the robot's current position, and the numbered markers indicate the visiting order of exploration tasks. The first task is selected for immediate execution.}
\label{fig:tour}
\end{figure}

\subsection{Dual-Source Frontier Generation}\label{subsec:frontiers}

Conventional frontier-based exploration acquires new environmental observations along boundaries between known and unknown space. For quadruped robots, further observation of partially observed terrain is also necessary to establish traversability and discover new motion connections. We therefore define two complementary types of frontiers: spatial frontiers and observation frontiers. Their distribution around reachable terrain is illustrated in Fig.~\ref{fig:frontiers}(a).

Spatial frontiers represent unknown ground boundaries near reachable terrain.
\begin{figure}[!t]
\centering
\includegraphics[width=\columnwidth]{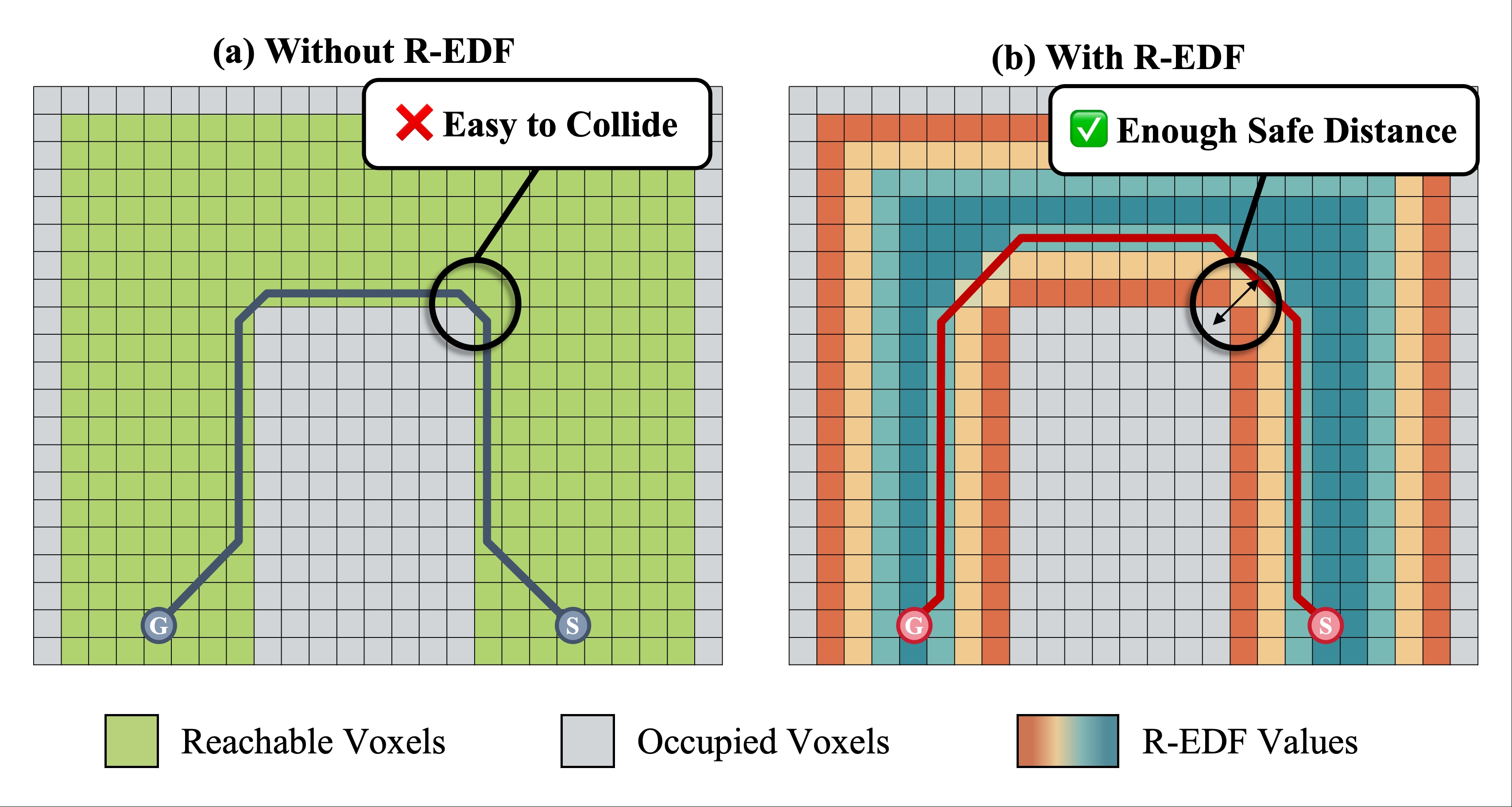}
\caption{Effect of the reachability-boundary distance field (R-EDF) on global path planning. (a) Without R-EDF, the geometric shortest path approaches the boundary of reachable terrain, leaving limited maneuvering space near corners. (b) Incorporating the R-EDF-based penalty favors paths with larger boundary margins.}
\label{fig:redf}
\end{figure}
 Since LiDAR rays may traverse the space above the ground while the underlying surface remains unobserved, candidate free voxels are examined downward along their respective voxel columns. If an unknown voxel is encountered before an occupied voxel, or no occupied structure is found within a bounded search range, the region is considered potential unknown ground. Unknown candidate voxels are directly considered potential unknown ground. For each reachable support, we examine the surrounding terrain along the four cardinal horizontal directions. A spatial frontier is generated when no known traversable support exists within the admissible elevation range in the examined column and potential unknown ground is present. By considering adjacent and extended motion ranges under the corresponding geometric constraints, spatial frontiers capture potential level, ascending, and descending terrain extensions, as illustrated in Fig.~\ref{fig:frontiers}(b).

Observation frontiers originate from the pending observation state introduced in Section~\ref{subsec:traversability}. As illustrated in the lower part of Fig.~\ref{fig:frontiers}(b), insufficient measurements within a support voxel or its surrounding neighborhood may prevent confirmation of terrain traversability. Pending supports with neighboring reachable supports within the admissible motion range are designated as observation frontiers, motivating additional terrain observations.

Both frontier types are incrementally updated as environmental geometry, observation states, and terrain reachability evolve.

\subsection{Frontier Clustering and Task Generation}\label{subsec:targets}

Spatially continuous frontier voxels often represent related exploration demands. We employ region growing based on horizontal proximity and local elevation continuity, allowing frontiers distributed along staircases and ramps to form coherent 3D clusters. Spatially extensive clusters are further partitioned, and small isolated clusters are filtered. The frontier voxel closest to the geometric median is selected as the cluster representative.

Since a frontier cluster describes a region requiring observation, its corresponding navigation target is determined according to terrain reachability. Based on the locations of the cluster representative and its members, we associate each cluster with an appropriate reachable support. A ray-based visibility check using the shared voxel map verifies line-of-sight visibility to at least one frontier voxel from the selected target.

Each exploration task comprises a frontier cluster, its representative center, and an associated reachable target. As the frontier set evolves, task identities are maintained through membership overlap between successive cluster updates to preserve continuity during task scheduling.

\subsection{Working-Band-Guided Task Scheduling}\label{subsec:tour}

The terrain adaptability of quadruped robots allows exploration tasks to span regions at different elevations. Frequent transitions between these regions, however, incur additional travel costs and repeated traversal of complex terrain. Moreover, ramps, staggered platforms, and local steps make fixed floor divisions unsuitable for describing general terrain connectivity. We therefore introduce working-band-guided task scheduling, which establishes the current exploration region from terrain actually traversed by the robot and coordinates exploration within this region with cross-level transitions.

\subsubsection{Working Band Determination and Task Classification}

As illustrated in Fig.~\ref{fig:band}(a), the Working Band is initialized from the robot's support height, body height, and corresponding vertical margins. During in-band exploration, the working band progressively expands with actual robot motion. Let $\mathcal T_t$ denote the set of valid sampling times accumulated during the current in-band exploration stage up to time $t$. The working band is defined as

\begin{equation}
\mathcal B_t=
\left[
\min_{\tau\in\mathcal T_t}z_g(\tau)-\delta_{\mathrm{down}},
\;
\max_{\tau\in\mathcal T_t}z_b(\tau)+\delta_{\mathrm{up}}
\right],
\label{eq:workingband}
\end{equation}

where $z_g(\tau)$ and $z_b(\tau)$ denote the associated terrain support height and the body reference height obtained from odometry at time $\tau$, respectively. The parameters $\delta_{\mathrm{down}}$ and $\delta_{\mathrm{up}}$ specify the lower and upper vertical margins of the working band. The working band expands according to the elevations actually traversed by the robot, accommodating local terrain variations without requiring predefined floor boundaries.

According to the current working band, exploration tasks are classified into In-Band Tasks and Cross-Level Tasks. An in-band task must satisfy two conditions: its representative frontier cluster center lies within the working band, and a complete path exists from the robot's current position to the associated target with all support nodes lying within the band.

As illustrated in Fig.~\ref{fig:band}(b), although the frontier on the right lies within the elevation range of the current working band, reaching its associated target requires traversing terrain outside the band. It is therefore classified as a cross-level task. By considering both frontier locations and complete connecting paths, task classification accounts for the actual terrain connectivity between exploration regions.

\subsubsection{In-Band Task Touring}

For exploration tasks within the current working band, we adopt open-tour planning to organize their visiting order. Since spatially adjacent targets may have substantially different travel distances, we compute the shortest path lengths between targets on the directed motion graph constrained by the working band and use them as travel costs.

To bound the computational complexity of online scheduling, a limited number of nearby tasks are selected according to their graph distances from the robot, and the corresponding travel cost matrix is constructed. Let $m$ denote the number of tasks under consideration and $\pi=(\pi_1,\ldots,\pi_m)$ their visiting order. The open-tour objective is formulated as

\begin{equation}
J(\pi)=
\widetilde C_{0,\pi_1}
+\sum_{k=1}^{m-1}C_{\pi_k,\pi_{k+1}}
+\lambda_\theta\sum_{k=1}^{m-1}\theta_k,
\label{eq:tour_objective}
\end{equation}

where $C_{ij}$ denotes the band-constrained graph path length between tasks $i$ and $j$, and index $0$ denotes the robot's current position. The initial travel cost $\widetilde{C}_{0,\pi_1}$ incorporates a heading-change penalty into the path length from the robot to the first task, with a cost preference for the ongoing task to reduce unnecessary target switching. The term $\theta_k$ denotes the horizontal turning angle between consecutive tour legs at task $\pi_k$, and $\lambda_\theta$ is the corresponding penalty weight.

We solve the ordering problem through dynamic programming over the visited task subset and the two most recently visited positions. When the ongoing task remains valid and its connecting path is consistent with the robot's current motion, it is retained as the first visit.

As shown in Fig.~\ref{fig:tour}, the resulting open tour determines the visiting order of exploration tasks within the current working band, with the first task selected for immediate execution. The task set and visiting order are updated in a receding-horizon manner as new environmental observations become available.

\subsubsection{Cross-Level Task Tracking and Mode Switching}

The overall working-band-guided task scheduling process is illustrated in Fig.~\ref{fig:pipeline}. When successive planning attempts identify no executable in-band tasks or repeatedly fail to generate valid execution paths, the working band constraint on path search is released, and the system enters the cross-level task tracking stage. The previous working band is retained as an elevation reference for the departure region. Tasks above this band are prioritized according to their graph distances from the robot. When no upper-level tasks are available, the next target is selected from the remaining reachable tasks.

On terrain connecting different elevations, such as staircases, new motion supports and exploration frontiers are progressively established as the robot moves. Cross-level task tracking maintains the continuity of the ongoing task and its nearby successor frontiers, allowing exploration to advance along newly established reachable terrain. This continuity reduces unnecessary target switches and reversals during cross-level motion.

During cross-level motion, a candidate working band is updated according to the robot's current support and body heights. Once the ongoing cross-level task and its nearby successor exploration demands are resolved, and an exploration task with a complete in-band path exists within the candidate band, a new working band is established and in-band task touring resumes. If the cross-level stage was triggered by repeated failures to execute in-band tasks, the robot is additionally required to enter terrain outside the previous working band.

Alternating between in-band task touring and cross-level task tracking allows the exploration process to be organized according to terrain connectivity established online.

\begin{figure*}[!t]
\centering
\includegraphics[trim=0 15.2bp 0 0,clip,width=.81\textwidth]{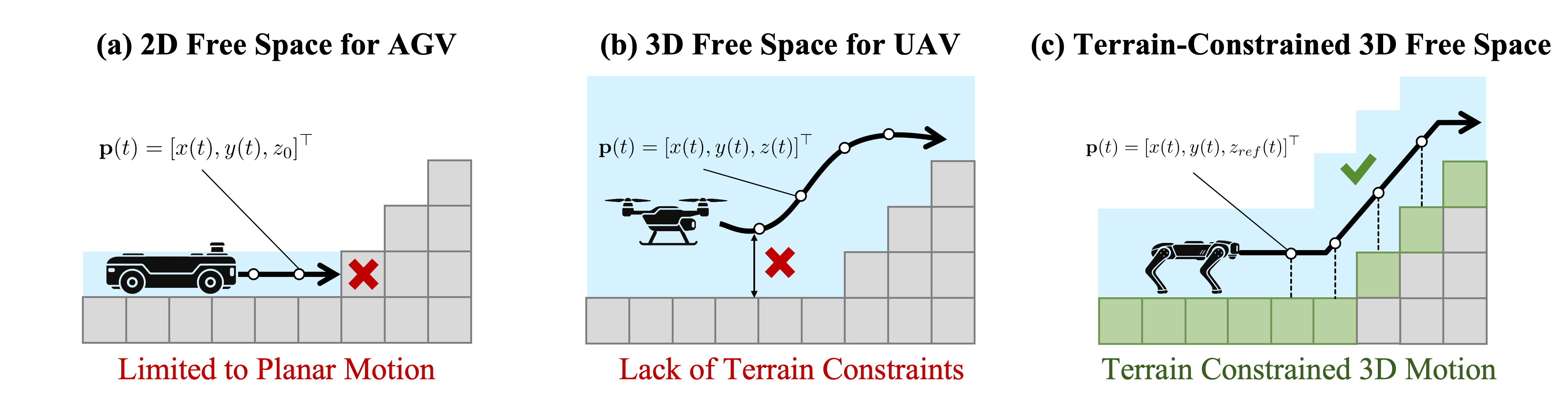}
\caption{Comparison of free-space representations for robot motion. (a) A planar free-space representation assumes a fixed elevation. (b) A general 3D free-space representation does not explicitly impose terrain support constraints. (c) Terrain-constrained 3D free space follows reachable supporting terrain, accommodating elevation changes during quadruped motion execution.}
\label{fig:supportspace}
\end{figure*}

\subsection{Global Path Planning}\label{subsec:globalpath}

Once the current exploration target is selected, we perform global path search on the directed motion graph established in Section~\ref{subsec:reachability}. When geometric path length alone is used as the search cost, the resulting path may approach the boundary of reachable terrain, leaving limited maneuvering space near corners, as illustrated in Fig.~\ref{fig:redf}(a). We therefore construct a reachability-boundary distance field, denoted R-EDF, to guide global path search toward terrain regions with larger boundary margins.

A reachable support is identified as a boundary node when an effective outgoing motion connection is absent in any of the four cardinal horizontal directions. Multi-source distance propagation is performed from these boundary nodes along directed motion connections, with distances truncated at a specified range. The resulting field represents discrete propagation distances from reachable terrain boundaries. The propagation distance for axial transitions is determined by their horizontal voxel span, while transitions with two nonzero horizontal displacement components use a diagonal step of $\sqrt{2}r$. The distance field is incrementally maintained as reachable terrain and its motion connections evolve.

Let $d$ denote the boundary distance associated with a support node. We define a distance-dependent penalty as

\begin{equation}
\psi(d)=
\max\left(
0,\frac{1}{d+\epsilon}
-\frac{1}{d_{\mathrm{ref}}+\epsilon}
\right),
\label{eq:redf_penalty}
\end{equation}

where $d_{\mathrm{ref}}$ specifies the influence range of the boundary penalty and $\epsilon$ is a regularization constant. Incorporating this penalty into the geometric transition length, the directed edge cost between nodes $u$ and $v$ is defined as

\begin{equation}
c(u,v)=
\|\mathbf x_v-\mathbf x_u\|_2
\left[
1+\lambda_{\mathrm{clr}}
\psi\big(\min(d_u,d_v)\big)
\right],
\label{eq:astar}
\end{equation}

where $\mathbf x_u$ and $\mathbf x_v$ denote the robot reference positions associated with the two nodes, $d_u$ and $d_v$ are their respective boundary distances, and $\lambda_{\mathrm{clr}}$ is the penalty weight.

As illustrated in Fig.~\ref{fig:redf}(b), the resulting cost favors paths through terrain regions with larger boundary margins. A* search is performed using this edge cost and a three-dimensional Euclidean distance heuristic. For in-band tasks, the search is additionally constrained to the current working band.

\subsection{Local Motion Execution}\label{sec:motion}

We employ SCAN-Planner \cite{zheng2026scan} to execute global exploration paths and adapt its free-space representation to the terrain-dependent locomotion of quadruped robots. As illustrated in Fig.~\ref{fig:supportspace}, planar free-space representations do not account for elevation changes, while general 3D free-space representations do not explicitly impose terrain support constraints. The motion space of a quadruped robot instead follows the supporting terrain and varies with terrain elevation.

In a voxel map, ground surfaces, stair treads, and ramps are represented as occupied structures while providing the physical support required for locomotion. Applying conventional obstacle inflation to these surfaces may cause inflated occupancy to intrude into the space required for terrain-following motion. We therefore exclude reachable supports and their associated ground structures from obstacle inflation and inflate the remaining occupied structures. Based on the robot's measured body-to-ground clearance and additional margins, bounded 3D free regions are constructed around and above reachable supports, while obstacle and terrain blockage constraints are retained elsewhere. These regions form the terrain-constrained 3D free space illustrated in Fig.~\ref{fig:supportspace}(c).

The resulting free-space representation and global terrain path are supplied to SCAN-Planner for continuous trajectory optimization and motion execution.

\section{Experimental Results}\label{sec:experiments}

We evaluate Quad-Explorer through comparative simulations, ablation studies, computational performance analysis, and real-world experiments to assess its exploration capability, the effectiveness of the proposed mechanisms, and its applicability to autonomous operation in complex environments.
\subsection{Comparative Experiments in Simulation}

\subsubsection{Experimental Setup and Evaluation Metrics}

We construct the simulation environments in MuJoCo and use a Unitree Go2 quadruped equipped with a Livox MID-360 LiDAR as the experimental platform. An existing reinforcement-learning-based locomotion controller \cite{WuT-RSS-26} enables the robot to traverse the terrain. We compare Quad-Explorer with three autonomous exploration methods: TARE \cite{cao2021tare}, FAEL \cite{huang2023fael}, and 3DMR \cite{freda20233dmultirobotexplorationtwolevel}.

\begin{figure*}[!t]
\centering
\includegraphics[width=.80\textwidth]{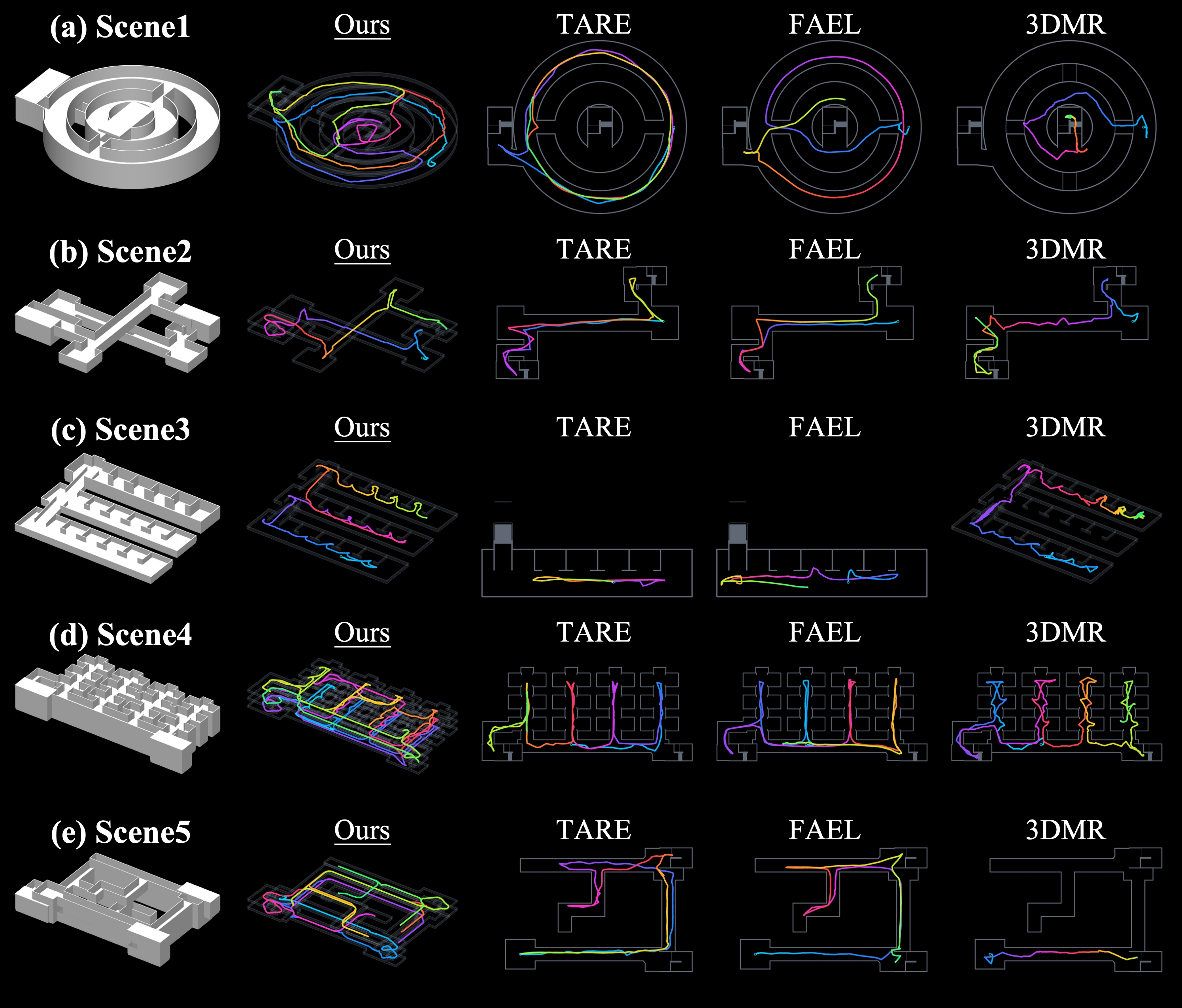}
\caption{Comparison of autonomous exploration trajectories in five simulated multi-elevation environments. Each row presents the environment geometry and the resulting exploration trajectories of Quad-Explorer, TARE, FAEL, and 3DMR. Quad-Explorer exploits staircases and sloped terrain to explore connected regions across different elevations, whereas the comparison methods leave substantial portions of the environments unexplored.}
\label{fig:simulation_trajectories}
\end{figure*}

\begin{figure*}[!t]
\centering
\includegraphics[width=\textwidth]{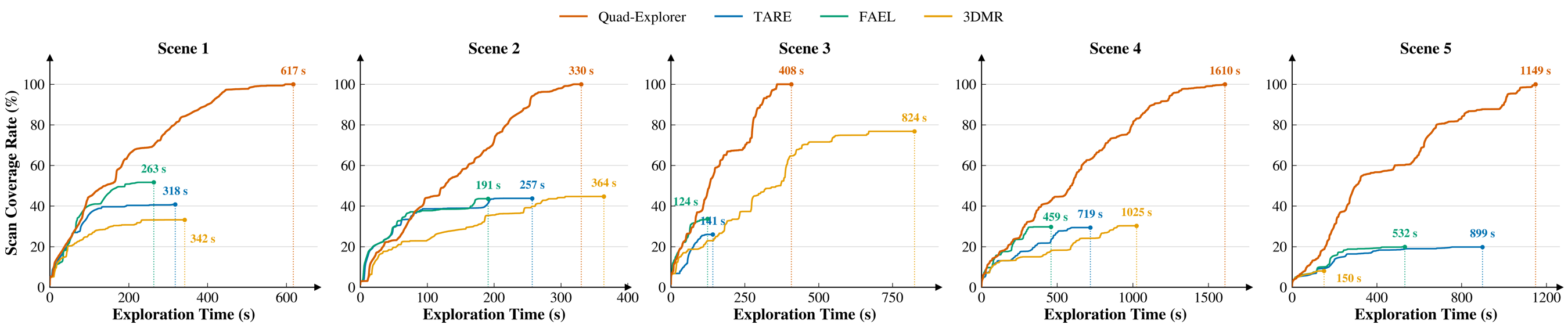}
\caption{Scan coverage rate over exploration time in five simulated multi-elevation environments. The curves compare Quad-Explorer, TARE, FAEL, and 3DMR. The dotted vertical lines and annotated times indicate the termination of each exploration run.}
\label{fig:simulation_coverage}
\end{figure*}

As shown in Fig.~\ref{fig:simulation_trajectories}, the experiments include five 3D environments with different spatial layouts and terrain characteristics, featuring staircases, steep slopes, and connections between regions at different elevations. We use exploration time, trajectory length, occupied volume, and scan coverage rate to evaluate exploration completeness and motion costs. Exploration time and trajectory length are measured up to the termination of each exploration run. Scan coverage rate is defined as the percentage of reference interior-surface voxels within the scene that are hit at least once by the accumulated LiDAR scans, with the numerator and denominator evaluated on the same voxel grid.

\subsubsection{Exploration in Complex Multi-Elevation Environments}

The exploration trajectories of different methods in the five simulated scenes are shown in Fig.~\ref{fig:simulation_trajectories}. In these experiments, TARE and FAEL have difficulty traversing staircases and the steep slope in Scene 3 due to limitations in terrain analysis, leaving exploration largely confined to their initial elevation regions. Although the traversability analysis of 3DMR accommodates staircases, the robot becomes stuck near the staircase in Scene 1 because of its viewpoint selection. In contrast, Quad-Explorer exploits terrain connections between regions at different elevations to continuously advance exploration in all five scenes.

\begin{table}[t]
\caption{Quantitative Comparison of Autonomous Exploration in Simulated Multi-Elevation Environments}
\label{tab:simulation_comparison}
\centering
\footnotesize
\setlength{\tabcolsep}{2pt}
\renewcommand{\arraystretch}{1.0}
\begin{tabular*}{\columnwidth}{@{\extracolsep{\fill}}clrrrr@{}}
\toprule
\multirow{2}{*}{Scene} & \multicolumn{1}{c}{\multirow{2}{*}{Method}} & \multicolumn{1}{c}{Exploration} & \multicolumn{1}{c}{Trajectory} & \multicolumn{1}{c}{Occupied} & \multicolumn{1}{c}{Scan Coverage} \\
 & & \multicolumn{1}{c}{Time (s)} & \multicolumn{1}{c}{Length (m)} & \multicolumn{1}{c}{Volume ($\mathrm{m}^3$)} & \multicolumn{1}{c}{Rate (\%)} \\
\midrule
\multirow{4}{*}{Scene~1} & \textbf{Ours} & \textbf{617.34} & \textbf{408.86} & \textbf{1066.06} & \textbf{100.00} \\
 & TARE & 318.00 & 274.81 & 435.00 & 40.80 \\
 & FAEL & 263.37 & 163.58 & 511.06 & 51.69 \\
 & 3DMR & 341.75 & 89.29 & 354.21 & 33.23 \\
\midrule
\multirow{4}{*}{Scene~2} & \textbf{Ours} & 330.39 & \textbf{213.80} & \textbf{706.05} & \textbf{100.00} \\
 & TARE & 256.98 & 166.96 & 309.21 & 43.79 \\
 & FAEL & 191.08 & 138.13 & 308.05 & 43.63 \\
 & 3DMR & \textbf{364.14} & 136.38 & 315.75 & 44.72 \\
\midrule
\multirow{4}{*}{Scene~3} & \textbf{Ours} & 407.56 & 224.22 & \textbf{449.59} & \textbf{100.00} \\
 & TARE & 141.17 & 51.24 & 116.90 & 26.00 \\
 & FAEL & 123.69 & 72.33 & 151.48 & 33.69 \\
 & 3DMR & \textbf{824.13} & \textbf{248.33} & 345.35 & 76.81 \\
\midrule
\multirow{4}{*}{Scene~4} & \textbf{Ours} & \textbf{1609.77} & \textbf{1054.05} & \textbf{2356.66} & \textbf{100.00} \\
 & TARE & 718.92 & 310.59 & 692.99 & 29.41 \\
 & FAEL & 458.82 & 312.44 & 701.06 & 29.75 \\
 & 3DMR & 1024.79 & 352.84 & 713.63 & 30.28 \\
\midrule
\multirow{4}{*}{Scene~5} & \textbf{Ours} & \textbf{1148.94} & \textbf{808.21} & \textbf{1615.36} & \textbf{100.00} \\
 & TARE & 898.69 & 235.11 & 320.23 & 19.82 \\
 & FAEL & 531.99 & 192.13 & 321.91 & 19.93 \\
 & 3DMR & 149.92 & 49.56 & 129.45 & 8.01 \\
\bottomrule
\end{tabular*}
\end{table}

Table~\ref{tab:simulation_comparison} presents the quantitative results, and Fig.~\ref{fig:simulation_coverage} shows the scan coverage rate over exploration time. Quad-Explorer achieves a scan coverage rate of 100\% in all five scenes under the adopted evaluation metric, whereas the comparison methods achieve coverage rates ranging from 8.01\% to 76.81\%. The shorter exploration times and trajectory lengths of some comparison methods correspond to their limited exploration coverage. In Scene 3, Quad-Explorer obtains more complete environmental observations than 3DMR while reducing exploration time and trajectory length by 50.55\% and 9.71\%, respectively. In Scene 4, Quad-Explorer completes an exploration trajectory of over 1 km and obtains an occupied volume of 2356.66 $\mathrm{m}^3$.

These results demonstrate the ability of Quad-Explorer to exploit the locomotion capabilities of quadruped robots for autonomous 3D exploration in complex environments spanning multiple elevations.

\subsection{Ablation Studies}

In the following ablation studies, reachable volume denotes the total volume of reachable support voxels, while occupied volume denotes the total volume of occupied voxels.

\subsubsection{Terrain-Aware Voxel Mapping}

\begin{figure}[t]
\centering
\includegraphics[width=\columnwidth]{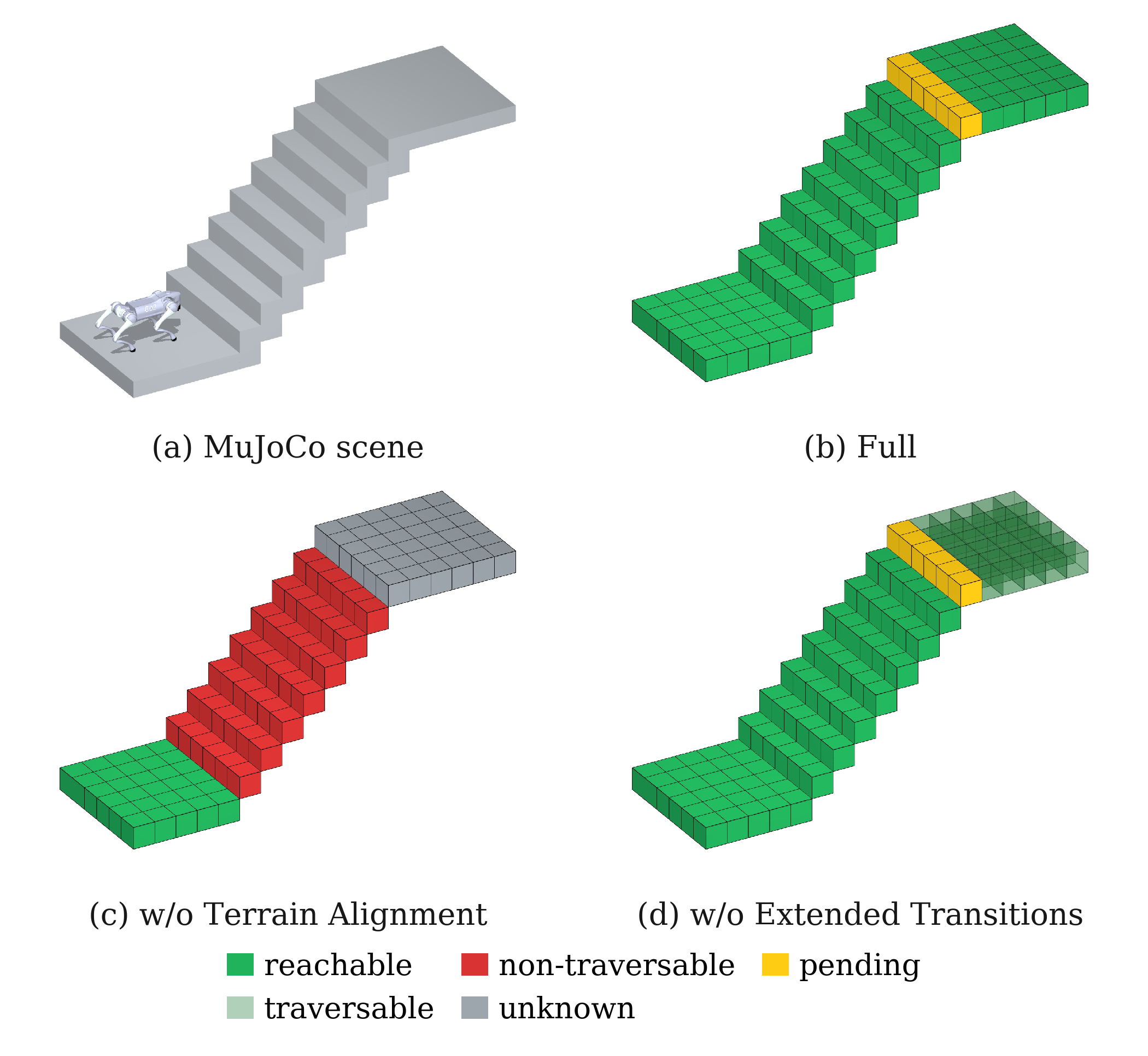}
\caption{Ablation study of terrain-aware voxel mapping. (a) A simulated staircase with a step height of 0.2~m and an inclination of $45^\circ$. (b) The full method establishes reachability from the lower platform to the upper platform. (c) Without terrain alignment, body collision evaluation incorrectly classifies the staircase as non-traversable. (d) Without extended transitions, pending voxels at the upper staircase edge interrupt reachability propagation, leaving the upper platform traversable but unreachable.}
\label{fig:mapping_ablation}
\end{figure}

To evaluate the terrain-aligned body collision model and extended motion transitions, we construct a staircase scenario in MuJoCo with a step height of 0.2 m and an inclination of $45^\circ$. The resulting terrain maps obtained by individually removing these two mechanisms are shown in Fig.~\ref{fig:mapping_ablation}.

\begin{table}[t]
\caption{Effect of Terrain Alignment and Extended Transitions on Terrain Reachability}
\label{tab:mapping_ablation}
\centering
\footnotesize
\setlength{\tabcolsep}{2pt}
\renewcommand{\arraystretch}{1.1}
\begin{tabular*}{\columnwidth}{@{\extracolsep{\fill}}lrr@{}}
\toprule
\multicolumn{1}{c}{Configuration} & \multicolumn{1}{c}{\shortstack{Reachable Volume\\($\mathrm{m}^3$)}} & \multicolumn{1}{c}{\shortstack{Occupied Volume\\($\mathrm{m}^3$)}} \\
\midrule
Full & \textbf{0.816} & \textbf{0.864} \\
w/o Terrain Alignment & 0.240 & 0.576 \\
w/o Extended Transitions & 0.576 & \textbf{0.864} \\
\bottomrule
\end{tabular*}
\end{table}

As shown in Fig.~\ref{fig:mapping_ablation}(c), without terrain alignment, the vertically oriented body model intersects the staircase geometry, causing the staircase to be classified as non-traversable. In Fig.~\ref{fig:mapping_ablation}(d), grazing-angle LiDAR observations at the upper staircase edge provide insufficient measurement evidence, resulting in pending voxels that interrupt reachability propagation when extended transitions are removed. Consequently, the traversable terrain on the upper platform remains unreachable. The full method identifies traversable supports along the staircase and establishes reachability to the upper platform, as shown in Fig.~\ref{fig:mapping_ablation}(b).

The quantitative results are summarized in Table~\ref{tab:mapping_ablation}. Removing terrain alignment and extended transitions reduces the reachable volume from 0.816 $\mathrm{m}^3$ to 0.240 $\mathrm{m}^3$ and 0.576 $\mathrm{m}^3$, respectively. Notably, the full method and the configuration without extended transitions obtain the same occupied volume, whereas their reachable volumes differ, illustrating the importance of terrain connectivity beyond environmental observation alone.

\subsubsection{Dual-Source Frontier Generation}

To evaluate the effectiveness of dual-source frontier generation, we compare three configurations: the full method, observation frontiers only, and spatial frontiers only.

\begin{table}[t]
\caption{Effect of Dual-Source Frontier Generation on Exploration Completeness}
\label{tab:frontier_ablation}
\centering
\footnotesize
\setlength{\tabcolsep}{2pt}
\renewcommand{\arraystretch}{1.1}
\begin{tabular*}{\columnwidth}{@{\extracolsep{\fill}}lrrrr@{}}
\toprule
\multicolumn{1}{c}{Configuration} & \multicolumn{1}{c}{\shortstack{Exploration\\Time (s)}} & \multicolumn{1}{c}{\shortstack{Trajectory\\Length (m)}} & \multicolumn{1}{c}{\shortstack{Reachable\\Volume ($\mathrm{m}^3$)}} & \multicolumn{1}{c}{\shortstack{Occupied\\Volume ($\mathrm{m}^3$)}} \\
\midrule
Full & \textbf{536.84} & \textbf{388.93} & \textbf{280.528} & \textbf{1038.464} \\
Observation Only & 127.29 & 87.72 & 79.056 & 314.376 \\
Spatial Only & 135.00 & 101.78 & 93.120 & 391.504 \\
\bottomrule
\end{tabular*}
\end{table}

When only observation frontiers are used, the absence of spatial frontiers prevents the robot from continuously expanding exploration into unknown terrain. When only spatial frontiers are used, sparse LiDAR observations leave numerous pending supports between reachable terrain and unknown ground, interrupting the generation of spatial frontiers. Both configurations exhaust their available frontiers and terminate exploration prematurely. The full method instead combines the discovery of unknown terrain with further observation of pending supports, allowing exploration to progress as new terrain connections become available.

As shown in Table~\ref{tab:frontier_ablation}, the reachable volumes obtained using only observation frontiers and spatial frontiers are 79.056 $\mathrm{m}^3$ and 93.120 $\mathrm{m}^3$, respectively, whereas the full method achieves a reachable volume of 280.528 $\mathrm{m}^3$ and an occupied volume of 1038.464 $\mathrm{m}^3$. These results demonstrate the complementary roles of the two frontier types in maintaining exploration continuity and improving exploration completeness.

\subsubsection{Working-Band-Guided Task Scheduling}

To evaluate working-band-guided task scheduling, we compare three configurations: the full method, global task touring without the working band, and global task touring with an elevation-dependent travel cost penalty.

\begin{table}[t]
\caption{Effect of Working-Band-Guided Task Scheduling on Exploration Efficiency}
\label{tab:working_band_ablation}
\centering
\footnotesize
\setlength{\tabcolsep}{2pt}
\renewcommand{\arraystretch}{1.1}
\begin{tabular*}{\columnwidth}{@{\extracolsep{\fill}}lrr@{}}
\toprule
\multicolumn{1}{c}{Configuration} & \multicolumn{1}{c}{\shortstack{Exploration Time\\(s)}} & \multicolumn{1}{c}{\shortstack{Trajectory Length\\(m)}} \\
\midrule
Full & 526.66 & 388.78 \\
w/o Working Band & \textbf{580.55} & \textbf{428.88} \\
Elevation-Penalized Tour & 541.34 & 399.24 \\
\bottomrule
\end{tabular*}
\end{table}

Without the working band, the robot tends to select exploration tasks at different elevations when approaching staircases, even before completing exploration of the current region, resulting in repeated inter-floor transitions. Introducing an elevation penalty reduces unnecessary transitions and improves exploration efficiency to some extent. However, the robot may still switch exploration targets and reverse its direction midway along a staircase, increasing the risk of losing balance during turning maneuvers. The proposed working-band mechanism coordinates in-band task touring and cross-level task tracking, reducing unnecessary transitions while maintaining continuity during cross-level exploration.

As shown in Table~\ref{tab:working_band_ablation}, the full method reduces exploration time and trajectory length by 9.28\% and 9.35\%, respectively, compared with the configuration without the working band. It also outperforms the elevation-penalized touring strategy in both metrics. These results illustrate the effectiveness of working-band-guided task scheduling in organizing exploration across different elevations and reducing unnecessary motion on complex terrain.

\subsection{Computational Performance Analysis}

\subsubsection{Runtime Analysis}

\begin{figure*}[!t]
\centering
\includegraphics[trim=0 12.0bp 0 0,clip,width=.76\textwidth]{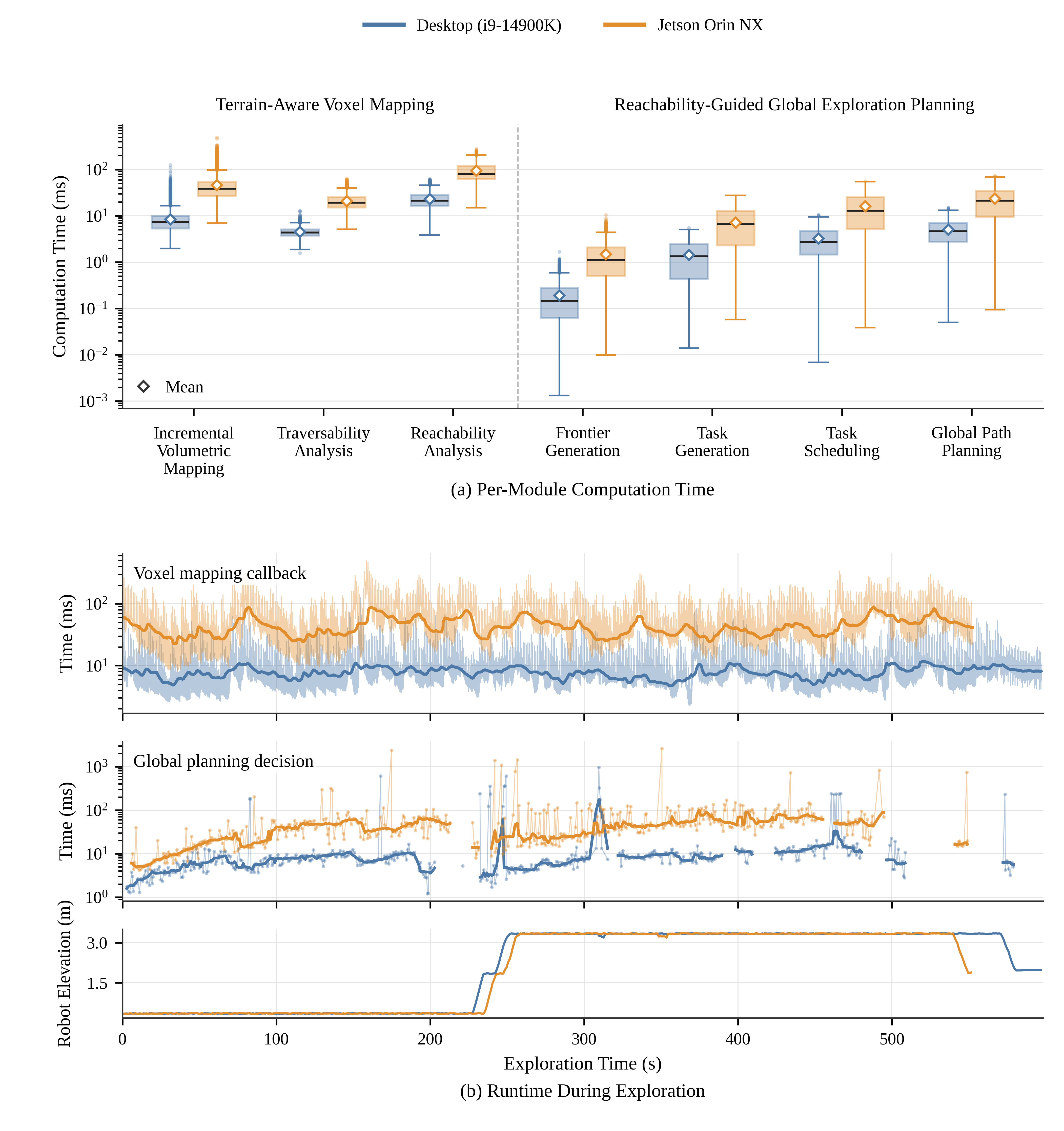}
\caption{Runtime performance of Quad-Explorer on a desktop computer (Intel Core i9-14900K) and an onboard computing platform (NVIDIA Jetson Orin NX). (a) Computation time distributions of the individual mapping and global exploration planning modules. (b) Voxel mapping callback and global planning decision times throughout exploration, together with the corresponding robot elevation profiles. Thin lines represent raw computation times, while thick lines indicate the 10-s rolling medians.}
\label{fig:runtime_analysis}
\end{figure*}

To evaluate the computational performance of Quad-Explorer, we conduct experiments on a desktop computer equipped with an Intel Core i9-14900K processor and an onboard NVIDIA Jetson Orin NX (16 GB). The computation times of individual modules and main processing events are summarized in Table~\ref{tab:runtime_performance}, with the per-module distributions shown in Fig.~\ref{fig:runtime_analysis}(a). Since mapping and global exploration planning operate asynchronously, module computation times and processing-event latencies are reported separately.

\begin{table}[!t]
\caption{Computational Performance of Quad-Explorer on Desktop and Onboard Platforms}
\label{tab:runtime_performance}
\centering
\footnotesize
\setlength{\tabcolsep}{1.25pt}
\renewcommand{\arraystretch}{1.0}
\begin{tabular*}{\columnwidth}{@{\extracolsep{\fill}}lrrrr@{}}
\toprule
\multicolumn{1}{c}{\multirow{3}{*}{Module}} & \multicolumn{2}{c}{Desktop} & \multicolumn{2}{c}{Jetson Orin NX} \\
 & \multicolumn{2}{c}{(i9-14900K)} & \multicolumn{2}{c}{(16 GB)} \\
\cmidrule(lr){2-3}\cmidrule(l){4-5}
 & \multicolumn{1}{c}{Mean (ms)} & \multicolumn{1}{c}{P95 (ms)} & \multicolumn{1}{c}{Mean (ms)} & \multicolumn{1}{c}{P95 (ms)} \\
\midrule
\multicolumn{5}{@{}l@{}}{\textit{Terrain-Aware Voxel Mapping}} \\
Incremental Volumetric Mapping & 8.367 & 16.026 & 45.737 & 98.880 \\
Traversability Analysis & 4.518 & 6.611 & 20.802 & 36.418 \\
Reachability Analysis & 22.904 & 37.740 & 94.407 & 180.935 \\
\midrule
\multicolumn{5}{@{}l@{}}{\textit{Reachability-Guided Global Exploration Planning}} \\
Frontier Generation & 0.189 & 0.519 & 1.471 & 3.958 \\
Task Generation & 1.428 & 2.839 & 7.147 & 15.111 \\
Task Scheduling & 3.202 & 7.069 & 16.216 & 40.610 \\
Global Path Planning & 5.002 & 10.657 & 23.513 & 54.379 \\
\midrule
\multicolumn{5}{@{}l@{}}{\textit{Runtime of Main Processing Events}} \\
Voxel Mapping Callback & 8.797 & 16.477 & 46.722 & 99.826 \\
Global Planning Decision & 20.238 & 19.741 & 70.446 & 128.166 \\
\bottomrule
\end{tabular*}
\end{table}

\begin{figure*}[!t]
\centering
\includegraphics[trim=0 19.8bp 0 0,clip,width=.80\textwidth]{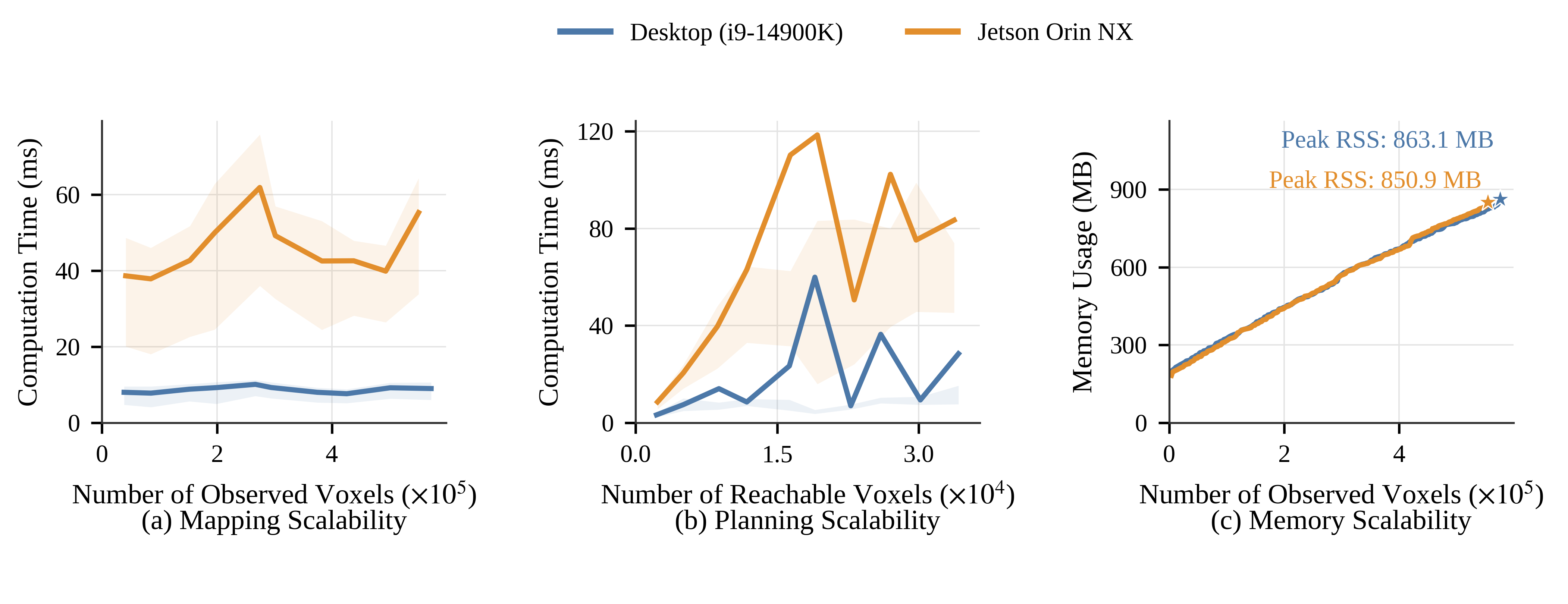}
\caption{Computational scalability of Quad-Explorer on desktop and onboard computing platforms. (a) Voxel mapping callback latency versus the number of observed voxels. (b) Global planning decision latency versus the number of reachable voxels. (c) Resident memory usage versus the number of observed voxels. Blue and orange curves represent the desktop and Jetson Orin NX platforms, respectively.}
\label{fig:computational_scalability}
\end{figure*}

Reachability analysis exhibits the largest average computation time among the individual modules on both platforms, with values of 22.90 ms and 94.41 ms, respectively. The individual modules of global exploration planning have average computation times below 24 ms on the onboard platform.

Fig.~\ref{fig:runtime_analysis}(b) illustrates the voxel mapping callback and global planning decision latencies throughout exploration, together with the corresponding robot elevation profiles. On the onboard platform, the average latencies of these processing events are 46.72 ms and 70.45 ms, with 95th-percentile values of 99.83 ms and 128.17 ms, respectively. Voxel mapping callback latency remains relatively stable throughout exploration, while global planning decision latency fluctuates as the exploration workload changes. The recorded exploration processes include both exploration at different elevations and cross-level transitions.

\subsubsection{Scalability Analysis}

Fig.~\ref{fig:computational_scalability} illustrates the computational scalability of Quad-Explorer on both platforms. As shown in Fig.~\ref{fig:computational_scalability}(a), voxel mapping callback latency remains relatively stable as the number of observed voxels increases. Global planning decision latency exhibits larger fluctuations as reachable terrain expands, reflecting changes in the exploration workload, as shown in Fig.~\ref{fig:computational_scalability}(b).

As shown in Fig.~\ref{fig:computational_scalability}(c), resident memory usage grows approximately linearly with the number of observed voxels. As the map expands to approximately $5.8\times10^5$ observed voxels, the recorded peak resident set sizes (RSS) on the desktop and onboard platforms are 863.1 MB and 850.9 MB, respectively. These results characterize the computational and memory requirements of Quad-Explorer over the tested range of map sizes and, together with the real-world experiments, demonstrate its feasibility for onboard autonomous exploration.

\subsection{Real-World Experiments}

\subsubsection{Experimental Platform}

Our real-world experiments are conducted on a Unitree Go2-W wheeled-legged robot equipped with a Livox Mid-360S LiDAR and an NVIDIA Jetson Orin NX (16 GB) onboard computing platform. We employ Elevator-LIO~\cite{zhang2026elevatorlio} for LiDAR-inertial state estimation and SCAN-Planner~\cite{zheng2026scan} for local motion planning. All modules, including state estimation, terrain-aware voxel mapping, global exploration planning, and local motion planning, run entirely on the onboard computing platform.

\subsubsection{Large-Scale Autonomous 3D Exploration}

\begin{figure*}[!t]
\centering
\includegraphics[width=.90\textwidth]{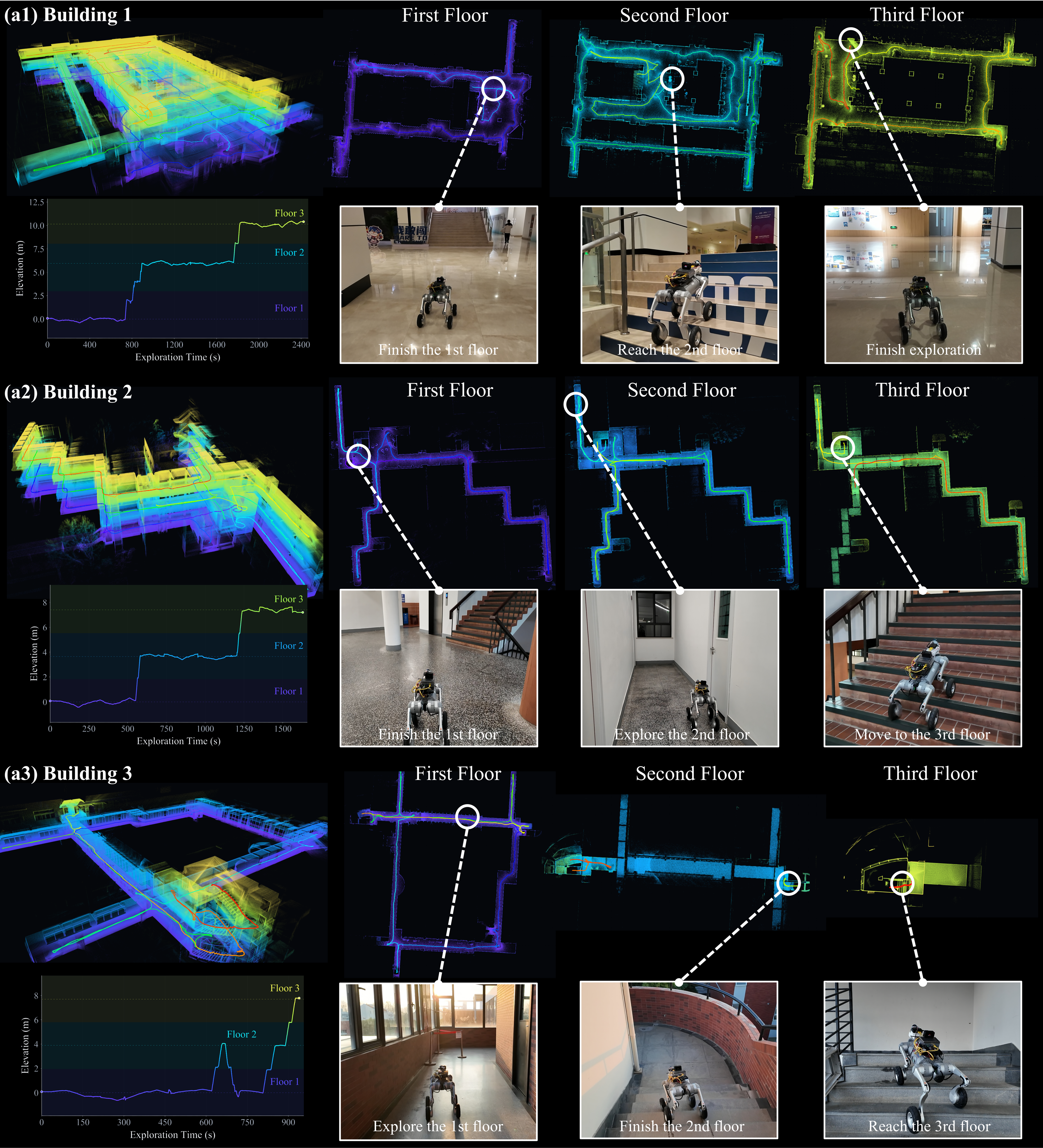}
\caption{Large-scale autonomous 3D exploration across three floors. (a1) Building 1, our most extensive exploration experiment, with a trajectory length of 1277.8 m and an exploration duration of 2424 s. (a2) Building 2, illustrating successive exploration across three floors. (a3) Building 3, where the robot returns to the first floor after encountering a blocked passage on the second floor and subsequently reaches the third floor via another staircase. Reconstructed 3D maps, floor-wise trajectories, elevation profiles, and representative snapshots illustrate the exploration processes.}
\label{fig:realworld_a}
\end{figure*}

\begin{figure*}[!t]
\centering
\includegraphics[width=.90\textwidth]{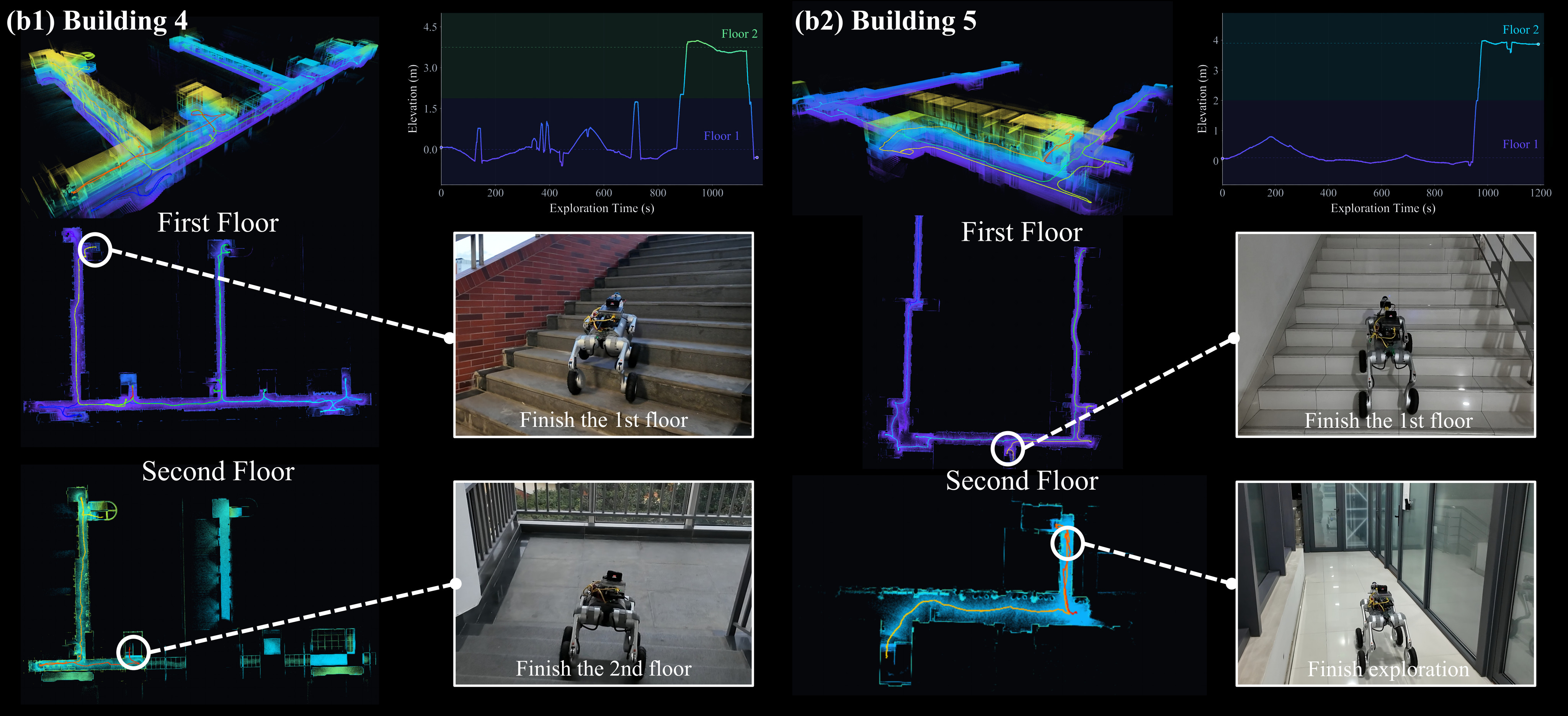}
\caption{Autonomous 3D exploration in two large-scale, two-floor buildings. (b1) Building~4, featuring terrain elevation variations and both ascending and descending inter-floor transitions. (b2) Building~5, spanning a horizontal extent of $103.0~\mathrm{m}\times84.7~\mathrm{m}$. The reconstructed maps, floor-wise trajectories, elevation profiles, and representative snapshots demonstrate autonomous exploration across extended spatial layouts and multiple elevations.}
\label{fig:realworld_b}
\end{figure*}

\begin{figure}[t]
\centering
\includegraphics[width=.90\columnwidth]{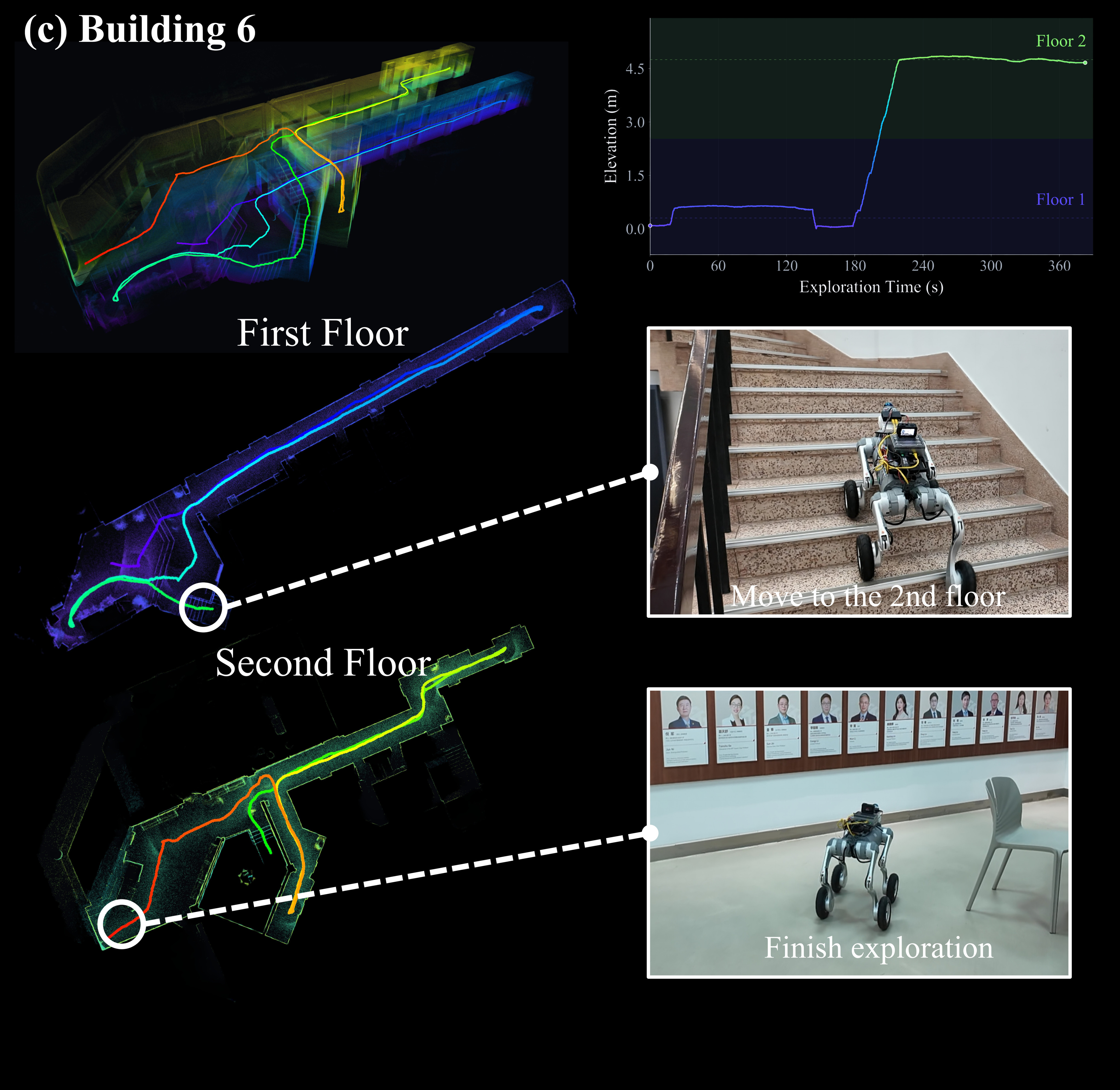}
\caption{Autonomous 3D exploration in Building~6, a two-floor environment. The robot explores the lower floor, autonomously ascends the staircase, and completes exploration of the upper floor. The resulting 3D map, floor-wise trajectories, elevation profile, and representative snapshots illustrate the exploration process, with a total trajectory length of 192.2~m over 383~s.}
\label{fig:realworld_c}
\end{figure}

To evaluate Quad-Explorer in complex real-world 3D environments, we conduct autonomous exploration experiments in six buildings with different spatial scales, layouts, and terrain structures. The experiments span three floors in Buildings 1--3 and two floors in Buildings 4--6. The robot successfully completes autonomous exploration of the designated areas in all six environments. The resulting 3D maps, floor-wise exploration trajectories, robot elevation profiles, and representative snapshots are shown in Figs.~\ref{fig:realworld_a}--\ref{fig:realworld_c}, with quantitative results summarized in Table~\ref{tab:realworld_exploration}.

\begin{table}[t]
\caption{Large-Scale Autonomous 3D Exploration Results in Six Real-World Buildings}
\label{tab:realworld_exploration}
\centering
\footnotesize
\setlength{\tabcolsep}{2pt}
\renewcommand{\arraystretch}{1.1}
\begin{tabular*}{\columnwidth}{@{\extracolsep{\fill}}ccrrr@{}}
\toprule
Building & \shortstack{Building Dimensions\\(m)} & \shortstack{Exploration\\Time\\(s)} & \shortstack{Occupied\\Volume\\($\mathrm{m}^3$)} & \shortstack{Trajectory\\Length\\(m)} \\
\midrule
1 & $73.2\times66.2\times13.2$ & 2424 & 7098.9 & 1277.8 \\
2 & $59.7\times58.5\times11.0$ & 1629 & 4390.5 & 896.0 \\
3 & $67.5\times60.5\times9.3$ & 939 & 1771.9 & 448.9 \\
4 & $87.4\times50.6\times7.3$ & 1165 & 2395.8 & 553.8 \\
5 & $103.0\times84.7\times9.1$ & 1191 & 2473.6 & 583.7 \\
6 & $46.3\times18.8\times7.6$ & 383 & 785.6 & 192.2 \\
\bottomrule
\end{tabular*}
\end{table}

Building 1 represents our most extensive exploration experiment, in which the robot travels 1277.8 m in 2424 s and obtains an occupied volume of 7098.9 $\mathrm{m}^3$. In Building 3, the robot initially ascends to the second floor via one staircase. Upon encountering a blocked passage, it returns to the first floor and subsequently reaches the third floor via another staircase to complete exploration. This process illustrates the ability of Quad-Explorer to adapt its exploration decisions to inter-floor terrain connectivity established online.

These experiments demonstrate that Quad-Explorer supports long-duration autonomous 3D exploration in real-world environments with diverse spatial layouts and terrain structures using onboard computational resources.

\subsubsection{Vision-Assisted Search-and-Rescue Application}

We further demonstrate the applicability of Quad-Explorer to search-and-rescue operations in a multi-level rubble environment. As shown in Fig.~\ref{fig:rescue_overview}, the robot autonomously traverses staircases, rough terrain, and narrow corridors while searching for a designated victim target in the unknown environment. We employ OWL-ViT Base Patch32 \cite{minderer2022owlvit} for visual object detection. Before the target is observed, the robot continues exploring using the proposed autonomous exploration strategy. Once the target enters the field of view, visual detections guide subsequent search and approach maneuvers.

The robot successfully finds the designated target during autonomous cross-level exploration. This demonstration illustrates how the autonomous 3D exploration capability of Quad-Explorer can be combined with visual perception to support search-and-rescue tasks in complex unknown environments.

\section{Conclusion}\label{sec:conclusion}

In this work, we have presented Quad-Explorer, a voxel-centric autonomous 3D exploration system for quadruped robots. By integrating terrain traversability and reachability analysis into incremental volumetric mapping, the proposed system establishes terrain connectivity from incomplete environmental observations. Dual-source frontier generation and working-band-guided task scheduling further exploit this terrain information to coordinate the discovery of unknown terrain, additional observations of partially observed terrain, and exploration across different elevations.

Extensive simulations and real-world experiments demonstrate the effectiveness and robustness of Quad-Explorer in complex 3D environments. The system achieves more complete exploration than the evaluated baseline methods in simulation and successfully conducts large-scale autonomous exploration in six real-world multi-floor buildings using onboard computational resources. A vision-assisted search-and-rescue demonstration further illustrates its potential for practical autonomous operations.

Future work will incorporate semantic terrain understanding and richer locomotion feasibility models to extend autonomous exploration to more challenging environments and tasks.

\bibliographystyle{IEEEtran}
\bibliography{references}
\end{document}